\documentclass{article}
\usepackage{microtype,graphicx,booktabs,array}
\usepackage[hyperfootnotes=false]{hyperref}

\usepackage[preprint]{icml2027}
\renewcommand{\today}{December 31, 2026}
\usepackage{amsmath,amssymb,mathtools,amsthm}
\theoremstyle{plain}
\newtheorem{theorem}{Theorem}[section]
\newtheorem{proposition}[theorem]{Proposition}
\newtheorem{lemma}[theorem]{Lemma}
\newtheorem{corollary}[theorem]{Corollary}
\newcommand{\E}{\mathbb E}

\newcommand{\Var}{\mathcal V}
\newcommand{\bias}{\mathcal D}
\newcommand{\abs}[1]{\lvert #1\rvert}
\newcommand{\norm}[1]{\lVert #1\rVert}
\newcommand{\arx}[1]{\href{https://arxiv.org/abs/#1}{arXiv:#1}}
\newcommand{\Tr}{\operatorname{tr}}
\newcommand{\cstar}{c_0}
\hypersetup{pdfsubject={Stochastic optimization on convex quadratics},colorlinks=true,citecolor=blue!55!black,linkcolor=blue!55!black,urlcolor=blue!55!black}
\icmltitlerunning{The Sample Cost of Long Gradient Steps}
\begin{document}
\lefthyphenmin=2\relax
\righthyphenmin=3\relax
\twocolumn[
\icmltitle{The Sample Cost of Long Gradient Steps}
\begin{icmlauthorlist}
\icmlauthor{Biswa Sengupta}{ind}
\end{icmlauthorlist}
\icmlaffiliation{ind}{Independent Researcher}
\icmlcorrespondingauthor{Biswa Sengupta}{\href{mailto:biswasengupta@gmail.com}{biswasengupta@gmail.com}}
\icmlkeywords{stochastic optimization, gradient descent, batch allocation, randomized stepsizes, formal verification}
\vskip 0.3in
]
\printAffiliationsAndNotice{}
\hypersetup{pdftitle={The Sample Cost of Long Gradient Steps},pdfauthor={Biswa Sengupta}}
\setcounter{dbltopnumber}{1}
\begin{abstract}
How many gradient samples preserve the gain from long steps? On convex quadratics with fixed per-sample covariance, any allocation of $B$ samples incurs worst-case terminal noise of order at least $\sigma^2 S/B$, where $S\ge1$ is the step sum. Under a residual bound, sorting the steps, appending a unit step and batching by length attain this order in exact arithmetic for $B\ge2(T+1)$. Redesigning $T$ steps at fixed sum gives a sharp constant. For $S\ge1.257$, $S=o(T^2)$ and $B/T\to\infty$, the optimal normalized noise $B\Var/S$ tends to $0.203632\ldots$. When $B/T\to\kappa\in(1,\infty)$ and $S/T\to\infty$ with $S=o(T^2)$, the limit increases by a factor $\kappa/(\kappa-1)$. On a rotated quadratic, sorting can corrupt even double-precision updates while preserving the exact terminal product.
\end{abstract}

\section{Introduction}

Suppose an exact-gradient method reaches its target in $T$ updates. How many samples preserve that accuracy when each gradient is noisy? Larger batches reduce noise without adding sequential updates. Where to spend the samples depends on which errors survive to the end.

On a fixed quadratic the noiseless update matrices commute. Every ordering gives the same final point in exact arithmetic. A gradient error, however, passes only through later updates. Moving a long step earlier lets subsequent steps damp its noise. In one example, reordering alone changes worst-case terminal noise by a factor of 57.

\paragraph{What determines the sample cost?}
One curvature forces noise of order at least $\sigma^2 S/B$ even with adaptive batches. Given a prescribed multiset satisfying \eqref{eq:clean}, decreasing order and a final unit step attain this scaling for $B\ge2(T+1)$. Some multisets need the extra step.

At fixed radius $R>0$ and noise $\sigma>0$, retaining worst-case loss $O(1/S)$ requires $B=\Omega(S^2)$. Every slot, including a zero step, also costs at least one sample. Under \eqref{eq:clean} the transformed schedule thus needs $\Theta(\max\{T,S^2\})$ samples.

\paragraph{What can schedule design improve?}
For fixed $T$ and $S$, we identify a sharp noise constant and the price of reserving one sample per slot. For fixed steps we optimize integer batches over unknown curvatures. We then test how the conclusions change under rounding and varying curvature.

\paragraph{Related work.}
Long steps accelerate exact gradient descent under fixed \citep{silver} and randomized schedules \citep{randomgsw,coupled,choice,canopy}. Related work studies intermediate growth \citep{fractal}, relative errors \citep{vernimmen}, momentum under noise \citep{noise} and stochastic schedules under strong convexity \citep{silverSGD,bai} or convexity \citep{grimmer,baiLong}. Proportional batching appears in a zeroth-order Silver bound \citep{zo}. \citet{scaling} study batch schedules through scaling laws.

On quadratics, \citet{longtails} attain the free-step rate \citep{woodworth} with Chebyshev steps. \citet{variation} study error propagation at fixed terminal polynomial. We prescribe a multiset or a sum and count every slot.

In a continuous-time regression model, \citet[Eq.~4.1]{perko} obtains exponential batch growth when the curvature is known, the transient term vanishes and the minimum batch constraint is inactive. \citet[Cor.~3.1]{chen} allocate samples by the square root of each update's influence on final risk in sketched regression. Their rule uses the population covariance. Our integer allocation must work across the entire curvature interval without knowing the spectrum.

\citet{shen} prove minimax equivalence of feedback and randomized plans for joint averaging and batching with fixed positive steps and i.i.d.\ noise. For the last iterate with random paths, we give one hard instance with at most $T$ curvatures. The same $9/8$ rounding factor is sharp over integer budgets.

\pagebreak[3]
\section{The sample cost of acceleration}\label{sec:cost}

\subsection{Prescribed steps}

Normalize smoothness to one and translate the minimizer to zero. For $f_H(x)=x^\top Hx/2$, $0\preceq H\preceq I$, draw a path $q$ of $T$ nonnegative steps with probability $p_q$ from a finite law. Every path has sum $S\ge1$. Suppress $q$ where convenient. The update is
\begin{equation}
 x_t=(I-h_t H)x_{t-1}-h_t\xi_t,\qquad 1\le t\le T .
 \label{eq:dynamics}
\end{equation}
Choose $b_t\in\mathbb N_{\ge1}$ before observing $\xi_t$, with $\sum_t b_t=B$ on every run. The past $\mathcal F_{t-1}$ includes the path, the batch choice and any randomization already used. Assume
\begin{equation}
 \E_{t-1}\xi_t=0,\qquad
 \E_{t-1}\xi_t\xi_t^\top=\sigma^2\Sigma/b_t,
 \label{eq:noise}
\end{equation}
where $\Sigma\succeq0$ and $\Tr\Sigma=1$. The adversary chooses $(H,\Sigma,x_0)$ once before the path draw. The covariance shape is common to all paths, steps and histories. Here $\E_{t-1}$ conditions on $\mathcal F_{t-1}$. Independent sample averages are one example. We count training samples even at zero steps.

Write $P_q(z)=\prod_{t=1}^T(1-zh_{qt})$ and $P_{q,>t}$ for the product over later steps. Define the noiseless coefficient
\[
 \bias=\tfrac12\max_{0\le z\le1} z\,\E_q P_q(z)^2 .
\]
We include any independent random choice of ordering in the path. An allocation chosen before training may depend on the sampled path and on independent random bits, but has no access to the instance. Let $\Var$ be the supremum, over all finite dimensions, admissible instances and noise laws, of the expected loss above the noiseless run on the same path, divided by $\sigma^2>0$. The initial norm is bounded by $R$.

\begin{lemma}[Terminal noise]\label{lem:noise}
For batches chosen before observing gradients, possibly at random conditional on $q$, define
\begin{align}
 a_{qt}(z)&=\tfrac z2 h_{qt}^2 P_{q,>t}(z)^2,\nonumber\\
 V(z)&=\sum_q p_q\sum_t a_{qt}(z)\,\E[1/b_t\mid q].
 \label{eq:scores}
\end{align}
Then $\Var=\max_{z\in[0,1]}V(z)$. The worst expected total loss is $R^2\bias+\sigma^2\Var$.
\end{lemma}
\begin{proof}
Unrolling \eqref{eq:dynamics} gives the noiseless vector $P_q(H)x_0$ minus $\sum_t h_{qt}P_{q,>t}(H)\xi_t$. Cross terms have zero expectation by conditioning on the later draw. In an eigenbasis of $H$ with eigenvalues $z_j$, let $s_j$ be the diagonal of $\Sigma$. Equation~\eqref{eq:noise} gives noise $\sigma^2\sum_j s_j V(z_j)$. This convex combination is bounded by the maximum. A diagonal matrix with one coordinate attaining the clean maximum and one attaining the noise maximum realizes the sum, by placing $x_0$ in the first and all noise in the second. For predictable batches the same expansion holds at each fixed instance with the reciprocal expectations taken under that instance.
\end{proof}

\begin{theorem}[One additional update]\label{thm:cost}
Set $\cstar=(1-e^{-1})^2/2$. For any order chosen before observations and every predictable allocation with $B\ge T$,
\begin{equation}
 \Var\ \ge\ \cstar\, S/B .
 \label{eq:lower}
\end{equation}
Suppose in addition that the noiseless polynomial satisfies
\begin{equation}
 S z\,\E_q P_q(z)^2\le1 \quad(0\le z\le1).
 \label{eq:clean}
\end{equation}
Sort each path in decreasing order, allowing ties, then append a unit step. Write $n=T+1$. For $B>n$, Algorithm~\ref{alg:transfer} yields
\begin{equation}
 \bias_{\rm new}\le\bias,\qquad
 \Var_{\rm new}\le \frac{7(S+1)}{4(B-n)}.
 \label{eq:upper}
\end{equation}
If every path contains a zero, one may replace a zero by the final unit step and take $n=T$.
\end{theorem}

\begin{algorithm}[t]
\caption{Batch allocation for a noiseless schedule}\label{alg:transfer}
\begin{algorithmic}[1]
\REQUIRE A path of sum $S$, $B$ larger than the final length
\STATE Optionally remove one zero if every path has one.
\STATE Sort in decreasing order, then append $1$.
\STATE Denote this list by $(g_1,\ldots,g_n)$.
\FOR{$i=1,\ldots,n$}
 \STATE $b_i\gets 1+\lfloor (B-n)g_i/(S+1)\rfloor$
\ENDFOR
\STATE Distribute the remaining $B-\sum_i b_i$ samples arbitrarily.
\STATE Run \eqref{eq:dynamics} with steps $g_i$ and batches $b_i$.
\end{algorithmic}
\end{algorithm}

\paragraph{Why feedback cannot beat the sample bound.}
Choose the scalar curvature $z=1/S$. On every path, $0\le P_q(z)\le e^{-1}$ since $0\le zh_t\le1$. Telescoping and Cauchy--Schwarz give, for every realized allocation,
\begin{align*}
 1-P_q(z)&=z\sum_t h_tP_{q,>t}(z),\\
 \sum_t \frac{h_t^2 P_{q,>t}(z)^2}{b_t}
 &\ge \frac{(1-P_q(z))^2}{z^2B}.
\end{align*}
Multiply by $z/2$ and take expectations. The same instance works across paths, even when batches depend on noisy iterates. This proves \eqref{eq:lower}. Appendix~\ref{app:lean} gives the corresponding finite-outcome induction.

\paragraph{Total loss.}
At $z=1/(3S)$, the product is at least $1-\sum_t zh_t=2/3$. This gives $\bias\ge2/(27S)$. Using the two-coordinate construction in Lemma~\ref{lem:noise} and the pathwise inequality above gives the simultaneous lower bound
\[
 \frac{2R^2}{27S}+\cstar\frac{\sigma^2 S}{B}.
\]
For the new schedule use $S+1$ in this lower bound. Under \eqref{eq:clean} and $B\ge2n$, the resulting worst-case total loss is therefore
\begin{equation}
 \Theta\!\left(\frac{R^2}{S}+\frac{\sigma^2 S}{B}\right).
 \label{eq:trade}
\end{equation}

\begin{corollary}[Prescribed growth]\label{cor:canopy}
Suppose \eqref{eq:clean} holds and $S_T=\Theta(T^p)$ with $p>1$. For fixed $R,\sigma>0$, the minimum sample budget for retaining $O(T^{-p})$ worst-case expected loss after the transformation is $\Theta(T^{2p})$. With $B=\Theta(T)$ the original law incurs noise $\Omega(T^{p-1})$.
\end{corollary}
\begin{proof}
Apply \eqref{eq:lower} to the relevant step sum and \eqref{eq:trade} to the transformed law. Since $2p>1$, the sufficient budget eventually exceeds $2n$.
\end{proof}

\paragraph{Three applications.}
Silver steps \citep{silver} have $T=2^m-1$, $\rho=1+\sqrt2$, $S=\rho^m-1$ and $p=\log_2\rho$. For the Chebyshev roots in Appendix~\ref{app:depth}, $S=2T(T+1)/3$ and $p=2$. The randomized Canopy law \citep{canopy} has $p=27/20$, requiring $\Theta(T^{27/10})$ samples. Appendix~\ref{app:canopy} checks the hypotheses. Even arbitrary sample reuse can face the same statistical exponent (Appendix~\ref{app:reuse}).

\subsection{The sharp noise constant at a fixed step sum}

Redesign the steps at fixed $S,T$. At $z=u/S$, many small factors give $P_q(z)\approx e^{-u}$. This suggests maximizing
\[
 L(u)=\frac{(1-e^{-u})^2}{2u}.
\]
Let $c_\star=1.25643\ldots$ be the positive root of $e^u=1+2u$ and put $c=\min\{S,c_\star\}$. Let $\mathfrak V(T,S,B)$ denote the infimum of $\Var$ over all finite laws with $T$ steps, common sum $S$, residual bound \eqref{eq:clean} and predictable allocations of $B$ samples.

\begin{theorem}[Sharp noise at fixed sum]\label{thm:sharpfloor}
For any law of Section~\ref{sec:cost} and predictable allocation, $B\Var/S\ge L(c)$, even without \eqref{eq:clean}. Write $\Delta_T=1/T+S/T^2$. As $T\to\infty$ with $1\le S=o(T^2)$ and $B/T\to\infty$, there are universal constants $a,b>0$ such that
\[
 a\Delta_T\le \frac{B\mathfrak V(T,S,B)}{S}-L(c)
 \le b\Big(\Delta_T+\frac{T}{B}\Big).
\]
The left inequality holds for every feasible triple. Deterministic steps and integer batches suffice on the right.
\end{theorem}

For $S\ge c_\star$ the limit is $L(c_\star)=0.203632\ldots$. At $B\ge T^2$ the excess has order $\Delta_T$. Splitting the sum into $T$ steps costs order $1/T$. For $S/T\to\infty$, \eqref{eq:clean} forces unequal steps, giving the larger penalty $S/T^2$.

\paragraph{What if batches stay small?}
Each slot costs at least one sample.

\begin{corollary}[Integer budgets]\label{cor:slots}
As $T\to\infty$, let $1\le S=o(T^2)$, $E=B-T$, $K_0=\min\{T,T^2/S\}$ and $U=B\mathfrak V(T,S,B)/S$. Uniformly for integers $B\ge T$,
\[
 U=\Theta\!\left(\frac{B}{E+K_0}\right).
\]
If $E/K_0\to\infty$, then $E\mathfrak V/S=L(c)+o(1)$.
\end{corollary}

If $S/T\to\infty$ and $B/T\to\kappa\in(1,\infty)$, $U\to\frac{\kappa}{\kappa-1}L(c_\star)$, or $0.232723$ at $\kappa=8$. With one sample per slot and $S\ge T$, $U=\Theta(S/T)$.

The limiting density of discretionary samples grows exponentially toward the end because earlier errors have more time to decay. For $S>T$, extra weight on the last Chebyshev blocks controls larger curvatures.

The $8.6$-fold gap compares a uniform bound of $7/4$ for prescribed multisets and length-based batches (Theorem~\ref{thm:cost}) with the sharp limit $0.203632\ldots$ for redesigned blocks at $S\ge c_\star$ and $B/T\to\infty$ (Theorem~\ref{thm:sharpfloor}). Appendix~\ref{app:slots} tests the two budget regimes and describes the Lean proof.

\section{Why one extra step suffices}\label{sec:proof}

In a quadratic eigenmode, for $a\ge b$ and one sample each, changing adjacent steps $(b,a)$ to $(a,b)$ changes the variance per unit noise by
\[
 a^2(1-zb)^2+b^2-b^2(1-za)^2-a^2
 =-2zab(a-b).
\]
Later steps multiply this difference by a square. Sorting is optimal for equal batches, yet the absolute cost can be large.

\subsection{The critical range}

Fix $0<z<1$, put $r=1-z$, and write $x_i=zh_i$ for the sorted original steps. Define
\[
 W_q(z)=\sum_i x_i\prod_{j>i}(1-x_j)^2 .
\]
A unit step at the end multiplies each earlier contribution by $r^2$. Algorithm~\ref{alg:transfer} assigns at least $(B-n)g_i/(S+1)$ samples to step $g_i$. Floors leave fewer than $n$ unassigned samples. By \eqref{eq:scores},
\begin{equation}
 V_{\rm new}(z)\le\frac{S+1}{2(B-n)}
 \left[z+r^2\E_q W_q(z)\right].
 \label{eq:goal}
\end{equation}
At $z=0,1$ the bracket is $0,1$, respectively. Write $s=zS$. If $s\le7/2$, at most one $x_i$ is at least two, and it must come first. Every suffix in $W_q$ then has magnitude at most one, so $W_q\le s$ and $z+r^2\E_q W_q\le7/2$.

Now let $s>7/2$. Terms with $x_i\ge2$ contribute at most $sP_q(z)^2$ since all omitted factors have magnitude at least one. Their mean is at most one by \eqref{eq:clean}. 
\paragraph{Why look at nearby curvatures?}
When $x_i=zh_i$ is just below two, an incoming error flips sign but barely shrinks. Many such steps can transmit noise even when the full residual is small. A slightly larger curvature turns these nearly neutral factors into expanding ones that \eqref{eq:clean} can detect. Averaging their log magnitudes over $[z(1+r/2),z(2-z)]\subset[0,1]$ prevents a single root from hiding the expansion.

\pagebreak[3]
\begin{lemma}[Nearby curvatures]\label{lem:near}
Let $v$ be uniform on $[1/2,1]$, $u=2-5r/6$, and define
\begin{align*}
 F_q&=\E_v P_q(z(1+rv))^2,\\
 \ell(x)&=\E_v\log\abs{1-(1+rv)x},\\
 t_q&=\prod_{x_i<u}(1-x_i)^2,\qquad
 L_q=\sum_{u\le x_i<2}\ell(x_i).
\end{align*}
For the contribution $W_{q,<2}$ from $x_i<2$,
\begin{align*}
 r W_{q,<2}&\le \tfrac65+\tfrac94 t_q L_q,\\
 2e\,t_q L_q&\le4F_q+\tfrac72\cdot\tfrac{27}{40}.
\end{align*}
\end{lemma}
\begin{proof}
Suppress $q$. Appendix~\ref{app:log} proves $\ell\ge0$ on $[u,\infty)$ and, for $0\le x<2$,
\[
 rx\le\tfrac65[1-(1-x)^2]+\tfrac94\mathbf1_{\{x\ge u\}}\ell(x).
\]
Multiply by the corresponding squared suffix and sum. The differences telescope to at most one. Every middle term has squared suffix at most $t$, since all tail steps follow it. This proves the first inequality.

If $t=0$ the second inequality is immediate. Otherwise the appendix gives $\ell(x)\ge(9/2)\log\abs{1-x}$ on the tail. Jensen's inequality yields
\[
 \log F\ge2\sum_i\ell(x_i)\ge 2L+\tfrac92\log t.
\]
Put $d=27/40$. Since $16d^7\ge1$,
\[
 2tL\le t\log(4F/t)+\tfrac72 t\log(d/t).
\]
Use $t\log(y/t)\le y/e$ for each term.
\end{proof}

\paragraph{Completion of Theorem~\ref{thm:cost}.}
The probe lies in $[z(1+r/2),z(2-z)]\subset[0,1]$. By \eqref{eq:clean}, $\E_q F_q\le2/[7(1+r/2)]$, so $r\E_q F_q\le4/21$. With $m=\E_q[t_qL_q]$, the bracket in \eqref{eq:goal} satisfies
\begin{align*}
 z+r^2\E_q W_q
 &\le 1+r^2+r/5+\tfrac94rm\\
 &\le \tfrac{11}5+\tfrac9{8e}\left(\tfrac{16}{21}+\tfrac72\cdot\tfrac{27}{40}\right)<\tfrac72 ,
\end{align*}
where $e>2.71$. The final step multiplies the clean residual by $1-z$, proving \eqref{eq:upper}.

\subsection{Why a permutation can fail}

Take $T$ identical steps $h=1+\rho$ with $\rho=(4T)^{-1/(2T)}$. For $zh\le1$, $SzP(z)^2\le Sz\exp(-2Sz)\le1/(2e)$. For $zh\ge1$, it is bounded by $2T\rho^{2T}=1/2$. Thus \eqref{eq:clean} holds. At $z=1$, applying Cauchy--Schwarz to the \emph{absolute} suffix responses gives
\[
 V(1)\ge \frac{h^2}{2B}
   \left(\frac{1-\rho^T}{1-\rho}\right)^2
  =\Omega\!\left(\frac{T^2}{B\log^2(4T)}\right).
\]
Indeed $1-\rho\le\log(4T)/(2T)$ and $\rho^T\le1/2$. All permutations agree. The ratio to $S/B$ is unbounded, even with adaptive batches. This example explains the placement of the extra step. Other step multisets can attain the target order without it.

\subsection{When the step lengths are also free}\label{sec:depth}

We recover the free-step rate of \citet{longtails}. Our converse allows random schedules and feedback in batch sizes.

\begin{theorem}[Update and sample budgets]\label{thm:depth}
Let $T\ge2$, $B\ge2T$, $R,\sigma>0$. Allow any finite law of $T$ nonnegative steps drawn before seeing the instance, dropping the restriction on the step sum. Allow any predictable allocation with total $B$. The smallest worst-case expected loss on the class of Section~\ref{sec:cost} is, up to universal constants,
\[
 \min\left\{R^2,\ \frac{R^2}{T^2}+\frac{\sigma R}{\sqrt B}\right\}.
\]
This order is attainable by last-iterate gradient descent without momentum.
\end{theorem}

\paragraph{Proof idea.}
The bias and the noise cannot both be arbitrarily small. If $\bias\le1/8$, the curvature $z=8\bias$ gives $\E_q P_q(z)^2\le1/4$. The telescoping argument then yields $\bias\Var\ge1/(64B)$, even when the step sum varies by path. The degree of the residual polynomial forces $\bias\ge1/[2(2T+1)^2]$. For the upper bound we choose the degree of a Chebyshev polynomial according to the noise level and apply Theorem~\ref{thm:cost}. Appendix~\ref{app:depth} gives the proof.

For fixed $R,\sigma$ this gives depth of order $B^{1/4}$ at loss of order $B^{-1/2}$ in exact arithmetic. This guarantee concerns the final point. An intermediate product can still be large, as Section~\ref{sec:cap} shows.

\begin{figure*}[t]
\centering
\includegraphics[width=.985\textwidth]{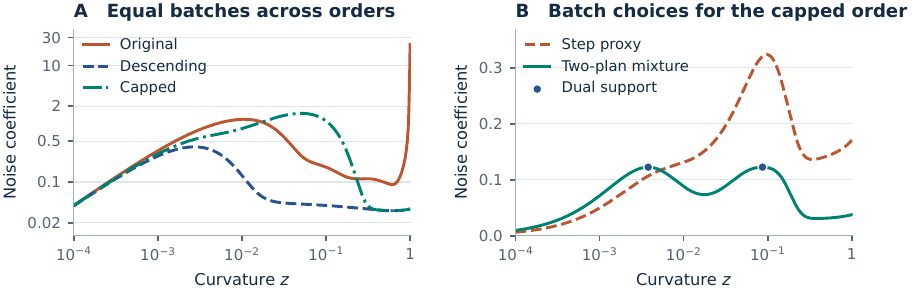}
\caption{Terminal noise on the eight Canopy paths with $T=74$ and $B=592$. \textbf{A.} At eight samples per step, three permutations give the same noiseless loss at every curvature. Their maximum noise coefficients differ by a factor of 57. \textbf{B.} After capping intermediate amplification, two interior curvatures give a lower bound for every allocation. A mixture of two batch plans nearly equalizes both peaks. The curves illustrate the profiles. The certificates cover the full interval, including zero.}
\label{fig:spectra}
\end{figure*}

\section{Optimal batches for a fixed order}\label{sec:game}

The rate bound can be conservative for short schedules. To find the best allocation for a specified law, let $g$ linearly interpolate $g(k)=1/k$ between consecutive positive integers. Write $\mathcal B$ for positive integer vectors with sum $B$ and $\mathcal M$ for their real relaxation with entries at least one. Let $\mathcal P$ be the probability measures on $[0,1]$.

\begin{theorem}[Finite curvature game]\label{thm:game}
The minimum worst-case noise coefficient over all predictable batch policies is
\begin{align}
 V^\star
 &=\min_{m_q\in\mathcal M}\ \max_{z\in[0,1]}
      \sum_q p_q \sum_t a_{qt}(z) g(m_{qt})\nonumber\\
 &=\max_{\mu\in\mathcal P}\sum_q p_q
     \min_{b\in\mathcal B}\sum_t\frac{\int a_{qt}\,d\mu}{b_t}.
 \label{eq:game}
\end{align}
Every optimal measure has at most $T$ atoms. A single diagonal quadratic using these atoms is hard for every policy. One independent uniform number suffices to implement the optimal batches given the path.
\end{theorem}
\begin{proof}
First consider preselected random allocations. Jensen gives $\E[1/b_t\mid q]\ge g(\E[b_t\mid q])$. For prescribed means $m_{qt}$ take cumulative sums $M_t$ on the path, $M_0=0$. With a common $U$ uniform on $[0,1)$, set
\[
 b_t=\lfloor U+M_t\rfloor-\lfloor U+M_{t-1}\rfloor.
\]
Each $b_t$ takes only the adjacent integers with the desired mean, attaining equality. Their sum is exactly $B$.

View a pure strategy as an allocation for each path. There are finitely many. The opponent chooses a point of the compact convex hull of their payoff vectors as $z$ varies. The finite-dimensional minimax theorem \citep{sion} allows us to exchange the minimum and maximum. A best reply to a measure separates over paths, giving the second line of \eqref{eq:game}.

Fix an optimal mixture of plans. Its profile is a polynomial of degree at most $2T-1$, vanishes at zero and has a positive maximum since $S>0$. Any optimal dual measure is supported on maximizers. Every interior maximizer is a root of multiplicity at least two of $V^\star-V(z)$, with at most one additional endpoint at $1$. There are at most $T$ maximizers.

Finally take $H$ diagonal on the support of an optimal measure and set $\Sigma$ diagonal with the corresponding probabilities. For any predictable allocation, Lemma~\ref{lem:noise} writes its normalized noise as the expectation of $\sum_t(\int a_{qt}\,d\mu)/b_t$. Each realized allocation has cost at least the path minimum. The same instance therefore proves the lower bound against feedback, and the preselected scheme attains the upper bound.
\end{proof}

\paragraph{Computing a best reply.}
Let $w_t=\int a_{qt}\,d\mu$. Start with $b_t=1$ and repeatedly increment an index maximizing
\begin{equation}
 \frac{w_t}{b_t(b_t+1)} .
 \label{eq:greedy}
\end{equation}
These are decreasing marginal gains, so the selected gains are the largest $B-T$ increments across all lists. This is classical separable resource allocation \citep{greedy,wright}. With a heap, it takes $O(T+(B-T)\log T)$ operations once the scores are known. A reverse pass per atom computes all the suffix products.

\paragraph{What rounding costs.}
For the relaxation of \eqref{eq:game}, replace $g(m)$ by $1/m$ and minimize over $\mathcal M$ on the dual side. On $[k,k+1]$ we have
\[
 m g(m)=1+\frac{(m-k)(k+1-m)}{k(k+1)}\le9/8.
\]
\citet[Thm.~2]{shen} assume integer $B/T>1$ and allow averaging. For the last iterate with arbitrary integer $B\ge T$, $h=(1,1/2)$ and $B=3$ attain $9/8$. Appendix~\ref{app:sharp} also shows when mixing helps.

\paragraph{Why the covariance assumption matters.}
With only a conditional trace bound, an adversary can excite a different curvature at each update. In \eqref{eq:game} the maximum then moves inside the sum over updates. Even for unit steps, Algorithm~\ref{alg:transfer} can lose a logarithmic factor. Appendix~\ref{app:rotate} gives the exact replacement rule.

\begin{figure*}[t]
\centering
\includegraphics[width=.99\textwidth]{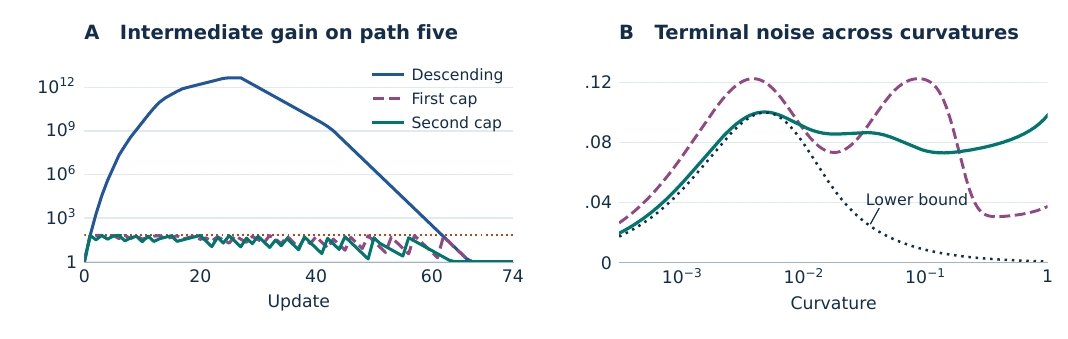}
\caption{\textbf{A.} Largest absolute product over blocks ending at each update, including the empty block, at curvature one on path five. The dotted line marks the cap of 65. \textbf{B.} Noise profiles of two capped orders on the original eight paths. The first uses its certified mixture. The second almost reaches the order-independent lower bound at its peak (Appendix~\ref{app:joint}).}
\label{fig:joint}
\end{figure*}

\section{Terminal accuracy and intermediate growth}\label{sec:cap}

Theorem~\ref{thm:cost} concerns expected terminal loss in exact arithmetic. For a path $q$ define its largest block gain by
\[
 A(q)=\max_{0\le z\le1}\ \max_{1\le i\le j\le T}
       \prod_{t=i}^j |1-zh_{qt}|.
\]
A large value can amplify rounding errors introduced partway through a run. The next result explains why a bound on $\E_q P_q^2$ cannot by itself imply numerical stability on every path.

\subsection{A limit of path averages}

\begin{proposition}[A rare unstable path]\label{prop:rare}
For each $n\ge3$ there is a law with $T=2n$, $S=5n$ and largest step four satisfying \eqref{eq:clean} with right side $7/8$. For every permutation of each multiset, even after inserting one arbitrary extra step, a positive-probability path has $A(q)\ge(3/2)^n$.
\end{proposition}
The construction assigns a small probability to a path consisting entirely of steps of size $5/2$. At curvature one, every such step amplifies by $3/2$. A single insertion leaves an uninterrupted run of at least $n$ factors (Appendix~\ref{app:rare}).

The equal-step example in Section~\ref{sec:proof} has the complementary behavior. Every contiguous product has magnitude at most one, yet no permutation attains order $S/B$ for the noise. These two requirements need separate checks.

\begin{figure*}[t]
\centering
\includegraphics[width=.975\linewidth]{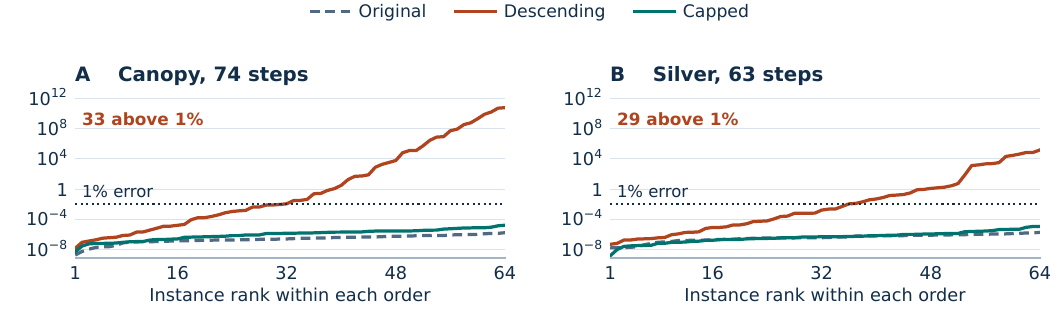}
\caption{\textbf{Rounding error on the same 64 rotated quadratics.} Absolute relative error in terminal loss under binary32, ranked separately for each order. The two schedules use the same cap of 65. The dotted line marks $1\%$ error.}
\label{fig:tests}
\end{figure*}

\subsection{Original, descending and capped orders}

The 17-node Canopy tree \citep{canopy} generates eight paths at $T=74$ with common sum $271.36496$ to five decimals and at least two zero slots each. We use $B=592$ samples per draw (Figure~\ref{fig:spectra} and Table~\ref{tab:finite}).

\begin{table}[t]
\centering
\caption{Worst terminal noise per unit variance on quadratics. All rows use 74 updates. Values are conservative upper bounds rounded up, within $0.0002$ of the corresponding plan's worst case. The step proxy minimizes $\sum_t h_t^2/b_t$. The endpoint rule optimizes at $z=1$. Unit steps have a smaller sum and a larger bias coefficient ($0.001239$ versus $0.000331$ for the permutations).}
\label{tab:finite}
\small
\begin{tabular*}{\columnwidth}{@{\extracolsep{\fill}}llr@{}}
\toprule
Order & Batches & $\Var$\\
\midrule
Original & Equal & 22.8663\\
Original & Step proxy & 42.7585\\
Original & Optimal at $z=1$ & 9.9025\\
\midrule
Descending & Equal & 0.4013\\
Descending & Step proxy & 0.1706\\
Descending + final $1$ & Algorithm~\ref{alg:transfer} & 0.2501\\
\midrule
Capped & Equal & 1.5087\\
Capped & Step proxy & 0.3237\\
Capped & Optimal at $z=1$ & 12.0026\\
Capped & Two-plan mixture & 0.1225\\
Second cap & Price at $0.0049$ & \textbf{0.1003}\\
\midrule
Unit steps & Equal & 0.0625\\
\bottomrule
\end{tabular*}
\end{table}

\paragraph{Sorting lowers terminal noise.}
Equal batches give worst-case noise coefficients of about $22.87$ in the original order and $0.40$ in descending order. Yet descending steps amplify a prefix on one path by $4.56\times10^{12}$ at $z=1$. The order that reduces terminal noise can put early iterates at risk.

\paragraph{A cap on every contiguous block.}
Let $E_I$ bound the largest absolute suffix product of the current prefix over curvatures in cell $I$. Partition $[0,1]$ into 64 equal cells. Start with $E_I=1$ and try each remaining step $h$ in decreasing order. Accept the first candidate satisfying
\begin{equation}
 E'_I=\max\big\{1,E_I\max_{z\in\partial I}\abs{1-zh}\big\}\le65
 \label{eq:cap}
\end{equation}
on every cell, then replace $E_I$ by $E'_I$. Here $\partial I$ consists of the two endpoints. For fixed $h$, convexity in $z$ bounds each factor by its endpoint maximum. Induction then bounds every product ending at the new step. The longest Canopy step alone has gain $64.26$. The same cap completes all eight paths and the 63-step Silver schedule, whose cell bound is below $34$. Other multisets may leave no admissible step. 

\paragraph{Capping changes where to spend samples.}
In the original order, allocating against $z=1$ solves the full problem. After capping, the same strategy costs more than 12 because the worst curvature moves into the interior. Balancing two interior peaks reduces the coefficient to about $0.1225$. A second priority under the same cap reaches $0.1003$, within $0.323\%$ of the optimum over \emph{all} permutations and allocations of these eight paths (Figure~\ref{fig:joint}). Appendix~\ref{app:cert} gives the exact certificates.

\section{Numerical experiments}\label{sec:tests}

\subsection{Fixed curvature}

\paragraph{Is sorting numerically safe?}
For ten Canopy horizons from 15 to 4,897 we sorted the steps, appended a unit step and set $B=8(T+1)$. At $T=1{,}023$ the grid maximum of $BV(z)/(S+1)$ fell from $11.52$ with equal batches to $0.233$ with Algorithm~\ref{alg:transfer}. Equal batches won at $T=15$ (Table~\ref{tab:horizons}A).

On a noiseless rotated quadratic at $T=127$, both orders ended in a unit step. The original order matched the reference loss \mbox{$5.73\times10^{-5}$} to three digits in binary64. Sorting raised it to \mbox{$8.43\times10^{10}$}. All 32 sorted runs exceeded $1\%$ relative error at each of four horizons (Table~\ref{tab:horizons}B). Even the sharp design produced nonfinite binary64 iterates at $S=32T$ (Appendix~\ref{app:slots}).

\paragraph{Do the noise predictions hold?}
Starting at the minimizer with $H=\operatorname{diag}(0.00475,1)$, we added unit-variance noise along $(1,1)^\top/\sqrt2$. All nine simulated means were within $0.91$ standard errors of prediction (Table~\ref{tab:forward}).

\paragraph{Does the cap transfer to Silver?}
On 64 rotated quadratics, descending order exceeded $1\%$ relative loss error in binary32 on 33 Canopy and 29 Silver ($m=6$) cases. A final unit step left both counts unchanged. No original or capped run crossed this threshold (Figure~\ref{fig:tests}). At the largest scale, capping Silver reduced the peak norm from $5.37\times10^9$ to $20.4$ and the loss from $6.29$ to $0.000295$.

On a wider grid, capped Silver exceeded $1\%$ error in 55 of 1,728 cases, all with reference loss below $2.1\times10^{-39}$. Its absolute errors stayed below $6.9\times10^{-9}$ (Appendix~\ref{app:fp}).

\begin{figure*}[t]
\centering
\includegraphics[width=.976\linewidth]{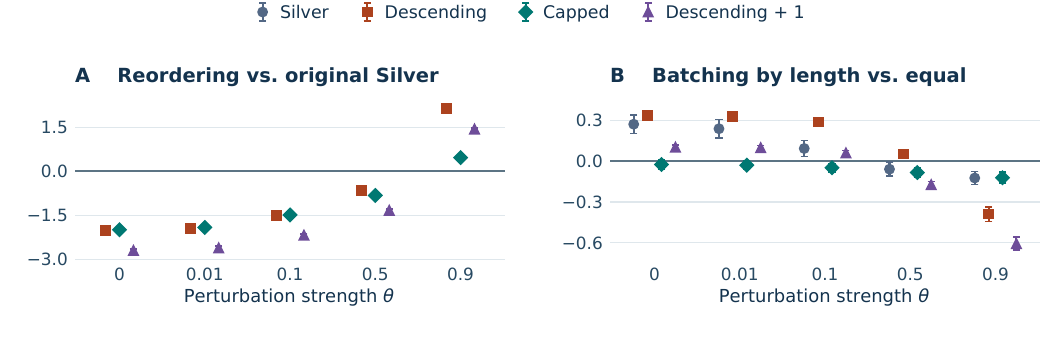}
\caption{\textbf{Changing curvature separates ordering from allocation.} Mean paired differences in terminal loss in units of $10^{-3}$ over 32,768 noise streams. Bars show two standard errors. \textbf{A.} Each order minus original Silver with length-based batches. Only the $+1$ variant changes the step sum. \textbf{B.} Length-based minus equal batches at fixed order. Negative values favor the change.}
\label{fig:perturb}
\end{figure*}

\subsection{When curvature changes}\label{sec:change}

\citet[Eq.~6.3]{geometry} exhibits failure with the largest Silver step first. Uniform permutations can even give exponential expected loss \citep[Thm.~1.1, $b=1$]{information}. Here one piecewise quadratic per horizon gives two-sided bounds for every order, with or without a final unit step.

\begin{proposition}[One instance for all Silver orders]\label{prop:change}
Let $\rho=1+\sqrt2$, $T=2^m-1$ with $m\ge2$, $D=\rho^m=S+1$ and $x_0=1$. Consider the 1-smooth convex function
\[
 f(x)=\begin{cases}x^2/2&x\ge0,\\ x^2/(2D)&x<0.\end{cases}
\]
For any permutation of the Silver steps, with or without a unit step appended at the end, let $h$ denote the first step. The final loss satisfies
\[
 \frac{(h-1)^2}{32D}\le f(x_{\rm end})\le\frac{(h-1)^2}{2D}.
\]
\end{proposition}
\begin{proof}
The gradient is continuous with slopes $1$ and $1/D$. Every Silver step exceeds one, so $x_1=1-h<0$. Each later step $g$ multiplies $x$ by $1-g/D$, since $g/D\le2/\rho^2<1/2$. These $g$ sum to at most $D$. The chord bound $\log(1-t)\ge-2t\log 2$ on $[0,1/2]$ puts the product in $[1/4,1]$.
\end{proof}

On this family, the first step is $\sqrt2$ in original order and $1+D/\rho^2$ in descending order, giving losses $\Theta(1/S)$ and $\Theta(S)$. A uniform permutation has median $\Theta(1/S)$ but mean $\Theta(S/T)$ on the same family (Appendix~\ref{app:nonquad}).

\paragraph{Does batching still help?}
We varied the strength $\theta$ of a log-cosh perturbation. The Hessian at the minimizer remained $H=\operatorname{diag}(1/200,1)$ with condition number 200. We used 63 Silver steps followed by a zero or unit step, $B=512$ and $\sigma=0.1$ (Appendix~\ref{app:perturb}).

With length-based batches, descending minus original loss went from $-0.002017$ at $\theta=0$ to $+0.002128$ at $\theta=0.9$ (Figure~\ref{fig:perturb}A). At $\theta=0.9$ the cap reduced descending loss by $0.00166$ but trailed original Silver by $0.000465$.

At $\theta=0$, batching by length raised loss in three orders and slightly lowered it under the cap (Figure~\ref{fig:perturb}B). Algorithm~\ref{alg:transfer} protects against interior curvatures, but here half the noise energy lies at $z=1$. With a final unit step, only its noise survives at $z=1$. It gets eight samples with equal batches and three by length, costing $0.000521$ in expectation against a saving of $0.000413$ at $z=1/200$ (Table~\ref{tab:nonquad}).

\paragraph{Does the ranking depend on noise?}
At $\theta=0.9$, sorting and adding a unit step raised loss by $0.001437$ at $\sigma=0.1$ but lowered it by $0.001736$ at $\sigma=0.2$. When \emph{both} orders ended in a unit step, sorting increased loss at both noise levels (Table~\ref{tab:sigma}).

\section{Discussion}

Under \eqref{eq:noise} and \eqref{eq:clean}, Algorithm~\ref{alg:transfer} attains the optimal sample complexity up to constants. An arbitrary permutation can incur exponentially more noise (Appendix~\ref{app:rare}). Check intermediate growth at the intended precision before sorting.

\paragraph{State-dependent noise.}
With multiplicative noise in finite-sum SGD, large intermediate iterates can inflate the gradient variance in proportion to $\norm{x_{t-1}}^2$ at step $t$. With eight samples per step in Appendix~\ref{app:mult}, the block cap of Section~\ref{sec:cap} cuts expected loss from \mbox{$6.19\times10^{15}$} after sorting to $0.0945$, still above the \mbox{$1.80\times10^{-5}$} for original Silver.

\begin{table}[!ht]
\centering
\caption{Scope of verification. See \hyperlink{artifacts}{Code and proofs}. Appendix~\ref{app:mult} uses exact arithmetic. Simulations are outside Lean.}
\label{tab:verification}
\small
\begin{tabular*}{\columnwidth}{@{\extracolsep{\fill}}>{\raggedright\arraybackslash}p{.348\columnwidth}>{\raggedright\arraybackslash}p{.591\columnwidth}@{}}
\toprule
Result & Evidence \\
\midrule
Transfer (Thm.~\ref{thm:cost}) &
Lean 4 checks finite feedback and scalar estimates. Integral bounds are analytic.\\\addlinespace[3pt]
Sharp limit and slots (Thm.~\ref{thm:sharpfloor}, Cor.~\ref{cor:slots}) &
Lean 4 checks the lower bound and Cor.~\ref{cor:slots} for finite outcomes. Theorem~\ref{thm:sharpfloor}'s rate proof is analytic.\\\addlinespace[3pt]
Free steps and allocation (Thms.~\ref{thm:depth}, \ref{thm:game}), Prop.~\ref{prop:change} &
Analytic proofs, including minimax exchange and the changing-curvature example.\\\addlinespace[3pt]
74-step certificates (App.~\ref{app:cert}) &
Lean 4 checks the first cap and polynomial bound. Exact arithmetic covers dual support and the second order.\\
\bottomrule
\end{tabular*}
\end{table}

Proposition~\ref{prop:rare} precludes uniform stability under a path-average bound alone. Finding an order that controls both terminal noise and every intermediate product under a per-path bound remains open.

\section*{Impact Statement}
Fewer updates may require more gradient samples. Reporting both costs and checking numerical stability can prevent misleading efficiency claims. We do not measure energy use.

\clearpage
\twocolumn[%
\begin{minipage}{\textwidth}
\hypertarget{artifacts}{}
\section*{Code and proofs}
The arXiv source archive includes \texttt{anc/}. From that directory, run \texttt{python3 verify.py} with Python 3.12 to regenerate the eight Canopy paths, check the rational certificates, replay the precision tests and check Tables~\ref{tab:horizons}, \ref{tab:nonquad} and~\ref{tab:sigma} against the archived estimates. It also recomputes the grid in Appendix~\ref{app:slots} and checks the archived proof logs. This command uses only the standard library. For a clean Lean~4 build of Corollary~\ref{cor:slots}, follow \texttt{anc/README.md}.

\smallskip
\noindent\small
\begin{tabular*}{\linewidth}{@{\extracolsep{\fill}}ll@{}}
\toprule
Material & Location within \texttt{anc/}\\
\midrule
Corollary~\ref{cor:slots} and budget experiment & \texttt{proofs/slots/SlotTerminal.lean}, \texttt{precision/slot\_grid.py}\\
Other Lean~4 proofs and audits & \texttt{proofs/}, \texttt{support/}, \texttt{companion/lean/}\\
Rational checks for Appendix~\ref{app:cert} & \texttt{support/two\_atoms.py}, \texttt{precision/priority.py}\\
Canopy generator and path comparison & \texttt{companion/solver/canopy.py}, \texttt{companion/link74.py}\\
Long horizons and sharp-design precision & \texttt{precision/forward\_stress.py}\\
Silver simulations and noise sensitivity & \texttt{precision/nonquadratic.py}, \texttt{precision/silver\_noise.py}\\
\bottomrule
\end{tabular*}
\end{minipage}
\vspace{1.2em}
]

\clearpage
\appendix
\onecolumn

\section{Details of the sample bound}

\subsection{Checking the three schedules}\label{app:canopy}

\paragraph{Silver.}
Let $\rho=1+\sqrt2$, $D=\rho^m$ and $T=2^m-1$. Write $\nu_2(i)$ for the largest $j$ such that $2^j$ divides $i$. The steps $h_i=1+\rho^{\nu_2(i)-1}$ for $1\le i\le T$ have sum $S=D-1$. Indeed, the next sequence concatenates two copies and inserts $1+\rho^{m-1}$ between them, and $2+\rho^{-1}=\rho$. The exact-gradient bound of \citet[Theorem~1]{silver} on $f(x)=zx^2/2$ from $x_0=1$ gives
\[
 \frac{zP(z)^2}{2}\le\frac{1}{1+\sqrt{4D^2-3}}\le\frac1{2D}.
\]
The last inequality follows by squaring $\sqrt{4D^2-3}\ge2D-1$. Hence $SzP(z)^2\le S/D<1$. Corollary~\ref{cor:canopy} yields $\Theta(T^{2\log_2\rho})$ samples at fixed noise for the transferred schedule.

\paragraph{Chebyshev.}
The trigonometric identity in Appendix~\ref{app:depth}, with $k=T$, gives $S=2T(T+1)/3$ and verifies \eqref{eq:clean}. Keeping its $O(T^{-2})$ bias scale at fixed noise requires $\Theta(T^4)$ samples. This step sum is outside the $o(T^2)$ regime of Theorem~\ref{thm:sharpfloor}.

\paragraph{Canopy.}
The only external input to the Canopy application is the exact-gradient result of \citet[Theorem~1.1 and Algorithm~1]{canopy}. The \hyperlink{artifacts}{ancillary files} in \texttt{anc/companion/} include the core Lean proof in \texttt{lean/}, the integer data and the exact generator \texttt{solver/canopy.py}. The script \texttt{link74.py} expands all 10,000 equiprobable choices at $T=74$ and recovers the eight paths and their masses. The risk bound below is needed only for the application to Canopy. The transfer theorem itself applies to any law satisfying its hypotheses. For $T\ge15$ the selected law has nonnegative steps with common sum $S_T$ and normalized smooth-convex risk
\[
 \frac{1}{4S_T+2}\le \frac{1250}{3711(T+1)^{27/20}}.
\]
Using $f(x)=zx^2/2$ and $x_0=1$ shows $z\E P_q(z)^2/2\le1/(4S_T+2)$, hence \eqref{eq:clean}. Rearrangement of the displayed bound gives $S_T=\Omega((T+1)^{27/20})$. For the matching upper estimate take $T\ge4897$, so the exponent is $p=27/20$ throughout the terminal recursion. At the $j$th large stage the slot variable is $E_j=(T+1)4^{-j}\ge64$. Write
\[
 Z_j=10^{-4}\lceil 10^4 E_j^p\rceil,\quad
 M_j=0.45105 Z_j,\quad W_j=1.4844 Z_j.
\]
An ordinary block contributes $M_j-1$ to the sum. The connector adds $1+M_j(1-2M_j/W_j)$. Thus the stage contributes at most $2M_j$. The large stages form a geometrically summable upper bound since $Z_j\le E_j^p+10^{-4}$. For a residual $E<64$ take $n=\lfloor E\rfloor$. The fixed table maps $n\ge2$ to $k<n$, mass $A_{n-k}$ and weight $B_n$. Append a block of this mass and the connector given above, set $E=k$ and stop when $E<2$. There are fewer than 64 such stages. They add a bounded amount, and padding contributes zero. This proves the claimed order. The lower bound on noise applies directly to the original law. The upper bound uses the modified order only on quadratics.

\subsection{The logarithmic estimate}\label{app:log}
Use the notation of Lemma~\ref{lem:near}. The probes retain strictly positive interval length for $0<z<1$. Each logarithmic singularity is integrable, and $F_q>0$ because $P_q(0)=1$ precludes vanishing on an interval.

\paragraph{Middle and large factors.}
For $x\ge u=2-5r/6$, the magnitude inside the logarithm is $(1+rv)x-1>0$. At $x=u$, this expression is concave in $r$, with endpoint values $1$ and $7(1+v)/6-1\ge3/4$. The logarithm is increasing and concave. At $r=1$ its mean in $v$ is at least the mean of its endpoint values, $(\log(3/4)+\log(4/3))/2=0$, by the chord bound. Concavity in $r$ gives $\ell(u)\ge0$, and monotonicity gives $\ell(x)\ge0$ for $x\ge u$. A second application of the chord bound, first in $r$ and then in $v$, gives
\[
 \ell(2)=\E_v\log(1+2rv)\ge r\E_v\log(1+2v)\ge(r/2)\log 6\ge 8r/9.
\]
The function $rx-(6/5)x(2-x)$ is convex in $x$ and equals $0$ and $2r$ at $u$ and $2$. The concave function $(9/4)\ell(x)$ dominates both endpoint values, hence dominates on the entire middle interval. For $0\le x<u$ the convex expression is nonpositive. This proves the first pointwise bound in the lemma.

\paragraph{Tail factors.}
For $0\le x<u$ and $x\ne1$ we claim
\begin{equation}
 \ell(x)\ \ge\ \tfrac92\log\abs{1-x}.
 \label{eq:log}
\end{equation}
For $x>1$ the magnitude increases and $\log\abs{1-x}\le0$. For $x<1$ put $w=rx/(1-x)$, so $-\log(1-x)\ge\log(1+w)$ and $\ell(x)=\log(1-x)+\E_v\log\abs{1-wv}$. It suffices to lower bound this last expectation by $-(7/2)\log(1+w)$.

For $0\le w\le1$, concavity in $w$ gives $\E_v\log(1-wv)\ge w\E_v\log(1-v)=-(1+\log2)w$. Use $\log(1+w)\ge w\log2$. For $w\ge1$, $1-wv$ is uniform on an interval of length $w/2$. Among intervals of length $a$, the mean of $\log|y|$ is minimized by centering at zero, where it is $\log(a/2)-1$. Indeed, if the interval straddles zero, integrate on either side and apply convexity of $d\log d-d$ to the two lengths. An interval lying entirely on one side has a larger mean by monotonicity in the distance to zero. Thus
\[
 \E_v\log\abs{1-wv}\ge\log(w/4)-1\ge-1-\log4\ge-\tfrac72\log2\ge-\tfrac72\log(1+w).
\]
For completeness, $\log2\ge2/3$ and $\log6\ge16/9$ follow by keeping one and five terms, respectively, in the positive series $2\sum_{k\ge0}a^{2k+1}/(2k+1)$ with $a=(y-1)/(y+1)$ for $\log y$, $y>1$.

\paragraph{Scope of the scalar check.}
Given the Jensen bound on $\log F_q$, Lean verifies the logarithmic majorization, the rational constant estimates and the last inequality in both ranges of $zS$. It uses $e\ge(1+1/256)^{256}\ge2.71$. The integral estimates above and the passage from the pathwise bounds to their expectations are analytical arguments.

\subsection{What the feedback proof checks}\label{app:lean}
One can prove \eqref{eq:lower} without treating a data-dependent batch sequence as deterministic. Write $G=\sum_t h_tP_{>t}(z)$ for the signed suffix sum. At a scalar state $x$ with remaining sample budget $b$, any real $u$ gives a lower bound on the conditional expected final square,
\[
             P(z)^2 x^2 + 2uG - b u^2 ,
\]
where the product and sum now range over the remaining path. For an empty suffix this is immediate. In the induction step the batch $k$ is fixed before the noise draw, and the next state has conditional second moment $(1-zh)^2x^2+h^2/k$ at unit variance. Use the inductive bound at budget $b-k$. If $P_+$ is the product after this update, the slack needed is precisely $(hP_+-ku)^2/k\ge0$. Finally $zG=1-P(z)$, so take $z=1/S$ and $u=(1-e^{-1})S/B$. This is the induction checked in Lean for finite outcomes and a policy with arbitrary memory.

\subsection{Proof of Theorem~\ref{thm:depth}}\label{app:depth}

\paragraph{Lower bound from the update count.}
We use the polynomial viewpoint on quadratic optimization \citep{accel,fractal}. Set $N=2T+1$. The polynomial $G(u)=u\E_q P_q(u^2)$ is odd of degree at most $N$, with $G'(0)=1$. Jensen gives $\max_{[-1,1]}|G|\le\sqrt{2\bias}$. Compare with
\[
 G_\star(u)=\frac{\sin(N\arcsin u)}{N},
\]
an odd polynomial since $N$ is odd. It has derivative one at zero and takes alternating values $\pm1/N$ at the $T+1$ positive points $\sin((2j+1)\pi/(2N))$, $0\le j\le T$. If $\max|G|<1/N$, then $G-G_\star$ has at least $T$ distinct positive roots, $T$ distinct negative roots and a zero of multiplicity at least three at the origin. This exceeds its degree, a contradiction. Thus the clean loss is at least $R^2/[2(2T+1)^2]$ on a scalar instance.

\paragraph{Lower bound from the sample count.}
If $\bias>1/8$, the bias alone gives the stated order as a lower bound. Otherwise $z=8\bias\in(0,1]$. On every path, telescoping and Cauchy--Schwarz give the lower bound $(1-P_q(z))^2/(2zB)$ for the normalized noise contribution after averaging the pathwise inequality over allocations conditional on $q$. Since $P^2+(1-P)^2\ge1/2$ and $\E_q P_q(z)^2\le1/4$, we obtain $\Var\ge1/(8zB)=1/(64\bias B)$. The worst loss is at least the larger of $R^2\bias$ and $\sigma^2/(64\bias B)$, hence at least $\sigma R/(8\sqrt B)$. Together the two lower bounds yield the claim. Neither requires identical step sums.

\paragraph{Construction.}
The accelerated bias and sampling terms are familiar from minibatch accelerated stochastic approximation \citep[Eq.~12]{woodworth}. On quadratics, \citet{longtails} already give a momentum-free construction with independent samples and bounded variance. Their implementation uses the same roots below and integer batches based on weights $4(2k+1)j^{-3/2}+17$. We apply the transfer theorem to these roots with length-proportional batching, one extra step and an exact budget on every path.

If $R\sqrt B/\sigma<1$, take zero steps throughout. Otherwise put
\[
 k=\left\lfloor\min\{T-1,\sqrt{R\sqrt B/\sigma}\}\right\rfloor,\quad
 M=2k+1,\qquad h_j=\frac{1}{\sin^2(j\pi/M)},\quad 1\le j\le k .
\]
The polynomial $\sin(M\arcsin u)/(Mu)$ is even with constant term one and roots $\pm\sin(j\pi/M)$, so it equals $P(u^2)$ for these steps. Its quadratic coefficient in $u$ is $-(M^2-1)/6$, by Taylor expansion at zero. Hence $S=(M^2-1)/6$, $\bias=1/(2M^2)$ and $SzP(z)^2\le S/M^2<1$. Add $T-1-k$ zero slots, sort and append one unit step. Theorem~\ref{thm:cost} bounds the total loss by a constant times $R^2/k^2+\sigma^2 k^2/B$. The choice of $k$ gives the stated upper bound, using the all-zero schedule whenever its bound is smaller.

At $T=74$ the full clean Chebyshev polynomial before any modification has $S=3700$. Its bias is only $1/44{,}402$, but \eqref{eq:lower} forces noise of at least $1.248$ at $B=592$ in every permutation. This illustrates the cost of minimizing bias in isolation.

\subsection{What sample reuse can change}\label{app:reuse}

Even perfect cancellation in a same-sample gradient difference can leave an unknown intercept. Here is a finite example of the statistical lower bound in stochastic convex optimization \citep{woodworth}.

\begin{proposition}[Reuse of samples]\label{prop:offset}
Let $R,\sigma>0$ and $0<4\varepsilon\le R^2$. There are two scalar quadratics with minimizers at distance $R$ from zero and gradient noise of variance $\sigma^2$ for which attaining expected excess loss at most $\varepsilon$ on both requires
\[
                B>\sigma^2 R^2/(32\varepsilon^2)
\]
independent samples. The learner may know the curvature, query each sample arbitrarily often and return any randomized function of its observations.
\end{proposition}
\begin{proof}
For $s\in\{-1,1\}$ take $f_s(x)=z(x-sR)^2/2$ with $z=4\varepsilon/R^2\le 1$. Write $m=zR$ and $p=m^2/(m^2+\sigma^2)$. Each fresh sample reveals the entire function $g_y(x)=zx-y$, where $y=sm/p$ with probability $p$ and $y=0$ otherwise. Its mean is $z(x-sR)$ and its variance is $m^2(1-p)/p=\sigma^2$. Repeated queries reveal no more than the intercept.

If $32B\varepsilon^2\le\sigma^2R^2$ then $2Bm^2\le\sigma^2$, hence $Bp<1/2$. All $B$ intercepts are zero with probability $(1-p)^B\ge 1-Bp>1/2$ under either sign. Conditional on that event the output has the same distribution for both signs. At each output $u$, the average of the two losses is $z(u^2+R^2)/2\ge 2\varepsilon$. Integrating over the learner's randomization gives an unconditional sign-averaged risk strictly greater than $\varepsilon$. This proves the claim. The formal proof checks the finite law, including finite mixtures of arbitrary estimators.

\end{proof}

\paragraph{Why exact differences do not suffice.}
For example, let $v_t=g_{y_t}(x_t)+(1-a_t)(v_{t-1}-g_{y_t}(x_{t-1}))$ and $e_t=v_t-\nabla f_s(x_t)$. Direct substitution gives $e_t=(1-a_t)e_{t-1}+a_t(sm-y_t)$. Setting $a_t=0$ preserves the previous error, while a positive refresh weight injects new noise. Guarantees for nonconvex stationarity \citep{storm} concern a different accuracy criterion. For a translation-equivariant linear output $P(z)x_0+\sum_{i=1}^B w_i y_i$ with deterministic coefficients, translating the minimizer by $c$ translates $x_0$ by $c$ and each $y_i$ by $zc$. Hence $\sum_i w_i=(1-P(z))/z$ and Cauchy--Schwarz bounds the noise contribution below by $\sigma^2(1-P(z))^2/(2zB)$. The sign argument also covers data-dependent weights.

\subsection{Proof of Theorem~\ref{thm:sharpfloor}}\label{app:sharpfloor}

Recall $L(u)=(1-e^{-u})^2/(2u)$, $e^{c_\star}=1+2c_\star$ with $c_\star>0$ and $c=\min\{S,c_\star\}$. Strict convexity gives a unique positive root $c_\star\in(1,2)$. Differentiating $L$ shows that it increases up to $c_\star$ and decreases thereafter. In particular $L(1)=\cstar$ and $L(c_\star)=0.20363218\ldots$.

\begin{proof}
\emph{Lower bound.}
Take any $0<u\le\min\{S,2\}$ and $z=u/S$. At most one factor $1-zh_t$ can be negative. If there is such a factor, $P_q(z)\le0$. Otherwise $P_q(z)\le e^{-u}$. The same telescoping argument as in Section~\ref{sec:cost} gives $B\Var/S\ge L(u)$. Taking $u=c$ proves the lower bound without \eqref{eq:clean}. Lean verifies this stronger inequality for the finite-outcome feedback model of Appendix~\ref{app:lean}.

\emph{The finite-length penalty.}
Let $M_q=\sum_i(h_{qi}/S)^2$ and $M=\E_q M_q$. At $z=c/S$,
\[
 P_q(z)\le \exp(-c-c^2 M_q/2).
\]
This follows from $\log(1-t)\le-t-t^2/2$ for $0\le t<1$ or from $P_q(z)\le0$ if a factor is nonpositive. Since $0\le M_q\le1$, concavity gives $1-e^{-c^2 M_q/2}\ge M_q(1-e^{-c^2/2})$. Expanding the squared telescoping bound and dropping the last nonnegative term yields
\[
 \frac{B\Var}{S}\ge L(c)+
    \frac{e^{-c}(1-e^{-c})(1-e^{-c^2/2})}{c}M .
\]
The coefficient of $M$ is bounded below by a positive constant on $[1,c_\star]$. Cauchy--Schwarz gives $M\ge1/T$. We next use \eqref{eq:clean} to prove $M\ge S/(32T^2)$.

Set $\bar P=\E_q P_q$, $N=2T+1$ and $r=16(T/S)^2$. We have $S\le N^2$ by the degree lower bound in Appendix~\ref{app:depth} and \eqref{eq:clean}, so $Sr>1$. Write $\sin(N\arcsin x)=xQ(x^2)$ with $\deg Q=T$. The odd binomial expansion gives
\[
 Q(-r)=\frac{\sinh(N\operatorname{arsinh}\sqrt r)}{\sqrt r}>0.
\]
In fact $\bar P(-r)\le Q(-r)/\sqrt S$. Otherwise $\beta=\bar P(-r)/Q(-r)>1/\sqrt S$. At the $T+1$ positive alternating extrema used in Appendix~\ref{app:depth}, $|x\bar P(x^2)|\le1/\sqrt S$ by Jensen. Therefore $\bar P-\beta Q$ alternates strictly in sign at the squares of those points. It has $T$ positive roots and the extra root $-r$, contradicting its degree.

Conversely, every factor at $-r$ is positive. Using $\log(1+t)\ge t-t^2/2$ for $t\ge0$ and Jensen gives
\[
 Sr-\frac{r^2 S^2}2M
 \le \log\bar P(-r)
 \le N\operatorname{arsinh}\sqrt r
 \le 12T^2/S .
\]
Substitution of $r$ proves the second lower bound on $M$. The maximum of the two bounds controls their sum up to a constant.

\emph{An allocation in continuous time.}
Count time backwards from the last update. Let $I(d)=\int_0^1e^{-dt}\,dt$ for real $d$ and $F_c(y)=yI(2y-c)$. We will approximate the density $e^{-ct}/I(c)$ of the sampling budget over this reversed time. Its key property is
\begin{equation}
     \frac{I(c)}2\max_{0\le y\le S}F_c(y)=L(c).
     \label{eq:shape}
\end{equation}
Indeed, for $d=2y-c$, differentiation gives
\[
 F_c'(y)=e^{-d}\left[1-c\int_0^1(1-t)e^{dt}\,dt\right].
\]
The bracket decreases strictly in $y$. At $y=c$ it equals $(1+2c-e^c)/c$, zero when $c=c_\star$ and nonnegative when $c=S$. Hence $c$ is a maximizer. Evaluating there gives \eqref{eq:shape}.

\emph{Discrete blocks.}
For the upper bound assume $B>T$ and take $T$ large enough that the block count below satisfies $K\ge128$. Take $K$ copies of a deterministic block with step sum $s=S/K$. Pad with zero steps to length $T$ if needed. Write $x=sz$, $y=Kx$ and define the block responses
\[
       A=P_{\rm block}(z)^2,\qquad
       W=z\sum_{i\text{ in block}}h_i P_{{\rm block},>i}(z)^2 .
\]
Give block $k$, indexed from $k=0$ at the end, weight $w_k=d_ke^{-ck/K}/Z$, with $d_k\ge1$ and $Z=\sum_{k=0}^{K-1}d_ke^{-ck/K}$. Assign $1+\lfloor(B-T)w_k h_i/s\rfloor$ samples to each step in that block, one to each padding step, then distribute the remainder. Since every later block contributes a factor $A$, Lemma~\ref{lem:noise} gives
\begin{equation}
 \frac{B}{S}V(z)\le \frac{B}{B-T}\frac{Z}{2K}
       W\sum_{k=0}^{K-1}e^{ck/K}A^k/d_k .
 \label{eq:blockshape}
\end{equation}
For $x\le1$, all factors are nonnegative, $A\le e^{-2x}$ and $W\le x$. On each of the $K$ equal cells the value of $e^{-dt}$ at the left endpoint is at most $e^{\max(d,0)/K}$ times its cell average. Thus
\[
 W\sum_k e^{ck/K}A^k/d_k\le
 \frac{y}{K}\sum_k e^{-(2y-c)k/K}\le e^{2x}F_c(y).
\]

\emph{Fitting the blocks into the horizon.}
For $S\le T$, set $K=T$ with one step $s=S/T$ per block. Then $x\le1$ and $yA^K\le ye^{-2y}\le1$. For $S>T$, take $K=\lfloor T^2/(4S)\rfloor$, so $s\ge4$. Both choices give $K\to\infty$ and $1/K=O(\Delta_T)$.

In the latter case, choose the smallest integer $j\ge1$ with $D_j=((2j+1)^2-1)/6\ge s-1$. In each block take the $j$ Chebyshev steps of Appendix~\ref{app:depth} multiplied by $\alpha=(s-1)/D_j$, in decreasing order, and append a unit step. Since
\[
 j+1\le(\sqrt{6s-5}+3)/2\le 2\sqrt s,
\]
the blocks need at most $2\sqrt{KS}\le T$ slots. Before the unit step the squared residual is at most $1/((2j+1)^2\alpha z)$ for $z>0$. This implies \eqref{eq:clean} for the scaled steps of sum $s-1$. The bracket in \eqref{eq:goal} for this deterministic block is $W$, so the proof of Theorem~\ref{thm:cost} gives $W\le7/2$. For $x>1$ we have $A\le 1/(6(s-1)z)\le1/(3x)$. The complete schedule satisfies \eqref{eq:clean} since $Kx A^K\le K/3^K$ for $x>1$ and $Kx A^K\le ye^{-2y}$ otherwise.

\emph{A uniform estimate.}
For both constructions let $d_k=10$ on the last twelve blocks ($0\le k<12$) and one elsewhere. These constants suffice for the proof. For $K\ge128$, the cell estimate gives $Z/K\le e^{c/K}I(c)+108/K$. Write $R_0=Ae^{c/K}$ and $J=W\sum_{k=0}^{K-1} R_0^k/d_k$. We prove $J\le e^{16/K}F_c(c)$ in four ranges. We use $1\le c\le c_\star<1.26$ and $F_c(c)=1-e^{-c}>0.63$.
\begin{enumerate}
\item If $y\le8$, then $x\le8/K$ and the earlier cell estimate gives $J\le e^{16/K}F_c(c)$.
\item If $y>8$ and $x\le1/20$, then $J\le e^{1/10}F_c(y)\le e^{1/10}/(2-1.26/8)<0.61$.
\item If $y>8$ and $1/20<x\le1$, then $R_0\le e^{-1.8x}$ since $c/K\le0.01$. Splitting at $k=12$ and using $1-e^{-1.8x}\ge x(1-e^{-1.8})$ gives
\[
 J\le \frac{x(1/10+R_0^{12})}{1-R_0}
   \le\frac{1/10+e^{-1.08}}{1-e^{-1.8}}<0.54 .
\]
\item If $x>1$, then $R_0\le e^{0.01}/3<0.34$, so $J\le(7/2)(1/10+0.34^{12})/(1-0.34)<0.54$.
\end{enumerate}
Consequently \eqref{eq:shape} and \eqref{eq:blockshape} give
\[
  \frac{B}{S}\Var\le \frac{B}{B-T}e^{16/K}
       \left(e^{c/K}+\frac{108}{K I(c)}\right)L(c).
\]
As $B/T\to\infty$ and $I(c)$ stays bounded away from zero, the excess is $O(T/B+1/K)$.
\end{proof}

This result concerns the leading noise coefficient at a fixed sum. The best joint leading constant for bias and noise remains open. The construction changes the prescribed multiset. The finite-length penalty and the upper construction use analytic proofs.

\paragraph{How quickly does the construction approach the limit?}
At $B=T^2$ we evaluated the two branches of the construction (Table~\ref{tab:sharp}). The two designs have $K=T$ when $S=T$ and $K=T/32$ when $S=8T$. For the latter design, reserving extra samples for the final twelve blocks is relatively costly at short horizons. The fraction of the budget affected by that choice falls as $K$ grows.

\begin{table}[!ht]
\centering
\caption{Normalized noise $BV(z)/S$ for the construction in Theorem~\ref{thm:sharpfloor}. Each group gives the value at $z=c_\star/S$, the maximum over a grid and the analytic upper bound above, all rounded to six decimals. The target is $0.203632\ldots$. Grid maxima are numerical estimates.}
\label{tab:sharp}
\small
\begin{tabular*}{.94\linewidth}{@{\extracolsep{\fill}}rrrrrrr@{}}
\toprule
&\multicolumn{3}{c}{$S=T$}&\multicolumn{3}{c}{$S=8T$}\\
\cmidrule(lr){2-4}\cmidrule(l){5-7}
$T$ & At $c_\star/S$ & Grid & Bound & At $c_\star/S$ & Grid & Bound\\
\midrule
4,096 & 0.212091 & 0.212094 & 0.214012 & 0.420689 & 0.426702 & 0.575124\\
16,384 & 0.205758 & 0.205758 & 0.206219 & 0.267957 & 0.268266 & 0.288470\\
65,536 & 0.204164 & 0.204164 & 0.204278 & 0.220399 & 0.220414 & 0.224368\\
262,144 & 0.203765 & 0.203765 & 0.203794 & 0.207868 & 0.207868 & 0.208787\\
\bottomrule
\end{tabular*}
\end{table}

We evaluated the forward variance recursion in binary64 on 1,025 equally spaced curvatures, 1,025 geometric points from $10^{-10}$ to one, their reflections about $1/2$ and $c_\star/S$. After assigning the mandatory counts and flooring the remaining shares, we distributed leftovers by decreasing fractional remainder. The bound applies to the exact construction. Numerical evaluation of the schedule and the bound is separate from the analytic proof.

\paragraph{Intermediate growth in the sharp construction.}
The bound in Appendix~\ref{app:sharpfloor} controls terminal noise in exact arithmetic. For $S/T\to\infty$, the blocks used here can amplify an intermediate perturbation exponentially in $S/T$. Indeed, minimality of $j$ gives $\alpha>D_{j-1}/D_j=(j-1)/(j+1)\ge1/2$ once $j\ge3$. For $m=\lfloor(2j+1)/8\rfloor$ the first $m$ steps satisfy $h_i=\alpha/\sin^2(i\pi/(2j+1))\ge2+\sqrt2$. Hence at $z=1$,
\[
 \prod_{i=1}^m |1-h_i|\ge(1+\sqrt2)^m,\qquad
 j=\Theta(\sqrt{s})=\Theta(S/T).
\]
The final unit step cancels this mode exactly. It cannot undo errors transferred to another mode by rounding.

\paragraph{Precision of the $S=8T$ design in Table~\ref{tab:sharp}.}
For $T=4{,}096$, $S=8T$ and $B=T^2$, we ran the noiseless updates from $x_0=(1,0)^\top$ on $H=\lambda I+(1-\lambda)ww^\top/\|w\|^2$. We used the nine orientations in Appendix~\ref{app:fp} and $\lambda=(1+25i)2^{-20}$ for $i=0,1,2,3$. All matrix entries are exactly representable in both precisions. The reference uses the generator's binary64 steps and eigenvalue products evaluated at 90 decimal digits. We used separate multiply, add and subtract operations and evaluated loss at the stored coordinates at the same 90-digit precision. Relative error exceeded $1\%$ in all 36 binary32 runs and in none of the binary64 runs, where the maximum was below $1.36\times10^{-7}$. These are selected stress cases.

\subsection{The cost of reserving one sample per slot}\label{app:slots}

\begin{proof}[Proof of Corollary~\ref{cor:slots}]
Recall $E=B-T$, $K_0=\min\{T,T^2/S\}$ and $U=B\mathfrak V(T,S,B)/S$. The interval $1\le S=o(T^2)$ ensures $K_0\to\infty$. We first bound how many slots can carry most of the response at $z=c/S$.

\emph{Concentration of step length.}
Use $\bar P$, $Q$ and $N=2T+1$ from Appendix~\ref{app:sharpfloor}. The alternating-extrema proof of $\bar P(-r)\le Q(-r)/\sqrt S$ holds for every $r>0$. For $Sr\ge1$, Jensen's inequality gives
\[
 \E_q\sum_i\log(1+rh_{qi})\le\log\bar P(-r)
 \le\log\frac{\sinh(N\operatorname{arsinh}\sqrt r)}{\sqrt{Sr}}\le3T\sqrt r .
\]
Set $C=3/\log 2$ and $J_q=\{i:rh_{qi}\ge1\}$. Since $\log(1+t)\ge(\log 2)\min\{t,1\}$ for $t\ge0$,
\[
 \E_q|J_q|\le CT\sqrt r,\qquad
 \E_q\sum_{i\notin J_q} h_{qi}/S\le\frac{CT}{S\sqrt r}.
\]

\emph{A lower bound with feedback.}
On the scalar instance $z=c/S$, put $v_{qi}=(h_{qi}/S)P_{q,>i}(z)$. As $c<2$, every factor has magnitude at most one. Thus $|v_{qi}|\le h_{qi}/S$, and telescoping gives $\sum_i v_{qi}=(1-P_q(z))/c\ge I(c)$. Each omitted slot costs at least one sample. On every run $\sum_{i\in J_q}b_i\le E+|J_q|$. Cauchy--Schwarz over paths, histories and retained indices gives
\[
 \left[\E\sum_{i\in J_q}v_{qi}\right]^2
 \le \E\sum_{i\in J_q}b_i\,\cdot\,\E\sum_{i\in J_q}v_{qi}^2/b_i.
\]
By \eqref{eq:noise}, the normalized scalar cost is $(cB/2)\E\sum_i v_{qi}^2/b_i$. Taking the infimum over laws and predictable allocations yields, with $[a]_+=\max\{a,0\}$,
\[
 U\ge \frac c2\left[I(c)-\frac{CT}{S\sqrt r}\right]_+^2\frac{B}{E+CT\sqrt r}.
\]
For $S\ge T$ take $r=(16T/S)^2$. Then $Sr\ge1$ eventually, $I(c)>1/2>C/16$ and $CT\sqrt r=16CK_0$. This proves $U=\Omega(B/(E+K_0))$. For $S\le T$, $E+K_0=B$ and $U\ge L(c)$ suffices.

\emph{Matching upper bound.}
Use the $K\asymp K_0$ blocks from Appendix~\ref{app:sharpfloor}. Start with one sample in each slot and spend any excess arbitrarily. Since $h_i^2/b_i\le s h_i$, for every curvature the normalized profile satisfies
\[
 \frac BS V(z)\le\frac{B}{2K}W\sum_{k=0}^{K-1}A^k.
\]
For $0<x=sz\le1$, the product of $W$ and the sum is at most $x/(1-e^{-2x})\le1/(1-e^{-2})$. For $x>1$, $W\le7/2$ and $A\le1/3$ give $21/4$. At $x=0$ the profile vanishes. Hence $U=O(B/K_0)$ even at $B=T$. For $E>0$, the weighted allocation in Appendix~\ref{app:sharpfloor} also gives $U\le(B/E)(1+O(1/K))L(c)$. Taking the better bound proves the order claim.

\emph{Sharp limit.}
Suppose $E/K_0\to\infty$. For $S\ge T$ choose $r=E/S$. Then $Sr=E\ge1$ eventually and
\[
 \frac{CT}{S\sqrt r}=\frac{CT\sqrt r}{E}=C\sqrt{K_0/E}=o(1).
\]
Multiplying the lower bound by $E/B$ now gives $E\mathfrak V/S\ge cI(c)^2/2-o(1)=L(c)-o(1)$. For $S\le T$, $E/T\to\infty$ and $(E/B)L(c)$ gives the same conclusion. The weighted upper bound matches in both cases.
\end{proof}

\paragraph{Why charge for zero steps?}
If padding were free, take $m=\lceil(T^2S)^{1/4}\rceil$. Then $m/T\to0$, $S/m^2\to0$ and $B/m\to\infty$ even at $B=T$. Apply Theorem~\ref{thm:sharpfloor} at horizon $m$ and pad with zeros. Deleting zero responses preserves the lower bound. The normalized optimum would be $L(c)+o(1)$, so the factor $\kappa/(\kappa-1)$ comes from mandatory samples.

\paragraph{A numerical test at fixed budget ratios.}
Set $T=8m^3$ and $S=mT$, so $S/T\to\infty$ and $S/T^2\to0$. For the blocks in Appendix~\ref{app:sharpfloor}, $G_B$ is the maximum of $BV(z)/S$ over the 3,074 grid points used in Table~\ref{tab:sharp}. We also repeated the noiseless precision test there at $\lambda=2^{-20}$. The last two columns count runs with relative loss error above $1\%$ or a nonfinite iterate, out of nine orientations. Parentheses count the nonfinite runs.

\begin{center}
\small
\setlength{\tabcolsep}{3pt}
\begin{tabular*}{.98\linewidth}{@{\extracolsep{\fill}}rrrrrrrrr@{}}
\toprule
$m$ & $T$ & $K$ & $G_T$ & $G_T/m$ & $G_{8T}$ & $G_{8T}-\tfrac87L(c_\star)$ & binary32 & binary64\\
\midrule
8 & 4,096 & 128 & 3.224563 & 0.403070 & 0.433067 & 0.200344 & 9 (0) & 0 (0)\\
16 & 32,768 & 512 & 6.454313 & 0.403395 & 0.288597 & 0.055875 & 9 (6) & 9 (0)\\
32 & 262,144 & 2,048 & 12.909241 & 0.403414 & 0.241890 & 0.009167 & 9 (6) & 9 (6)\\
\bottomrule
\end{tabular*}
\end{center}

Doubling $S/T$ nearly doubles $G_T$. At $m=32$, $G_{8T}$ is only $0.009167$ above the predicted limit, yet six binary64 runs produce nonfinite iterates. The grid tests feasible plans and cannot certify a continuum maximum or a finite optimum.

\paragraph{What Lean verifies.}
In \texttt{SlotTerminal.lean}, \texttt{Slot.terminal\_uniform} proves the order bound simultaneously for all integer $B\ge T$. The declaration \texttt{Slot.corollary25\_terminal} also proves the sharp and fixed-$\kappa$ limits. Policies can retain the full history and must spend exactly $B$ samples on every run. Each path's finite oracle depends on time, batch and state. The lower bound uses a scalar two-point oracle. The upper bound lifts a fixed plan to every dimension in supplied diagonalizing coordinates. The written proof covers general conditional laws under \eqref{eq:noise}.

Lean uses a separate construction. For $S>T$ it takes $K=\lfloor K_0/128\rfloor$ blocks of sum $s=S/K$. Each contains two copies of each Chebyshev level of degree $2^j$ for $j=d-1,\ldots,0$, with $d$ minimal such that $2(4^d-1)/3\ge s$. Indexing from $k=0$ at the end, the block weights are proportional to
\[
 e^{-ck/K}+\frac{16e^{-\delta k}}{1-e^{-\delta}},\qquad 0<\delta\le1/4 .
\]
The second term controls large curvatures and has bounded sum for fixed $\delta$. Taking $T\to\infty$ and then $\delta\downarrow0$ recovers the same limit. For $K_0\ge256$, \texttt{Slot.finite\_terminal} bounds the finite-outcome value by
\[
 2^{-19}\le\frac{E+K_0}{S}\,\mathfrak V_{\rm fin}\le10^6.
\]

\subsection{When the direction of the noise can change}\label{app:rotate}

Replace \eqref{eq:noise} by conditional mean zero and $\E_{t-1}\|\xi_t\|^2\le\sigma^2/b_t$. The law may depend on the path and update. Keep the Hessian fixed and all other assumptions of Section~\ref{sec:cost}. For $d_{qt}=\max_{0\le z\le1} a_{qt}(z)$, the exact minimax noise coefficient for a fixed ordered law becomes
\[
 \sum_q p_q\min_{b\in\mathcal B}\sum_t d_{qt}/b_t.
\]
Indeed, the conditional energy contributed by an update is bounded by its largest spectral response times its conditional variance. The mixed terms still have zero expectation, so choosing the minimizing allocation on each path suffices. Conversely, put one maximizing eigenvalue for every $(q,t)$ on the diagonal of a single Hessian. At update $t$ on path $q$ add an independent symmetric sign times $\sigma/\sqrt{b_t}$ on the corresponding coordinate. The conditional bound is attained for every realized batch. The path minimum lower bounds the resulting expected noise even with feedback. The greedy rule \eqref{eq:greedy} applies with $w_t=d_{qt}$. This adversary can observe the path, which need not be true of a fixed data distribution.

\paragraph{A logarithmic separation.}
Apply Algorithm~\ref{alg:transfer} to $n-1$ unit steps with $n\ge2$ and $B=2n$. The clean condition follows from $(1-z)^{2(n-1)}\le e^{-2(n-1)z}$. All $n$ resulting batches have size two. With fixed $\Sigma$ the geometric sum gives $\max_z V(z)=1/4$. With a trace bound only, the maximizing curvature with $k=n-t$ steps remaining is $1/(2k+1)$. The coefficient is
\[
 \frac14\sum_{k=0}^{n-1}\frac1{2k+1}
 \left(\frac{2k}{2k+1}\right)^{2k}=\Theta(\log n),
\]
where the power for $k=0$ is one, and all other powers lie in $[e^{-1},1]$. Here the loss comes from the allocation. Write $D=\sum_t\sqrt{d_t}$. Setting $b_t=1+\lfloor n\sqrt{d_t}/D\rfloor$ and distributing any remainder gives a coefficient at most $D^2/n=O(1)$ since $d_t\le1/[2(2k+1)]$. Theorem~\ref{thm:cost} supplies a constant lower bound. Thus the proportional rule can be suboptimal even when the schedule has no long steps.

\subsection{Proof of Proposition~\ref{prop:rare}}\label{app:rare}
\begin{proof}
With probability $1-p$ use $n$ copies of the pair $(4,1)$ and with probability $p$ use $2n$ copies of $5/2$, where $p=[20n(9/4)^{2n}]^{-1}$. Their residuals are $u^n$ and $w^n$, with
\[
 u=(1-4z)(1-z),\qquad w=(1-5z/2)^2 .
\]
For $0\le z\le1/4$, $(1-4z)^2(1+8z)\le1$, so
\[
 5nzu^{2n}\le 5nz/(1+8nz)\le5/8.
\]
For $1/4\le z\le1$, $-9/16\le u\le0$. Hence $u^2\le1/3$ and $3^n\ge8n$ give the same bound. The rare term $5nzp\,w^{2n}$ is at most $1/4$ since $w\le9/4$. Adding the two bounds establishes the claim about \eqref{eq:clean}.

At $z=1$, each original factor on the rare path has magnitude $3/2$. Inserting one step leaves at least $n$ consecutive original factors on one side.
\end{proof}

\paragraph{Ordering can change the rate.}
The deterministic path of $n$ unit steps followed by $n$ fours also has residual $u^n$, so it satisfies \eqref{eq:clean}. At $z=1$ the noise from the last unit step alone contributes $9^n/(2b_n)\ge9^n/(2B)$. Reversing the order and applying Algorithm~\ref{alg:transfer} gives $O(n/B)$ for $B\ge2(2n+1)$.

\section{Two exact allocation examples}\label{app:sharp}

\paragraph{A strict advantage for mixing.}
Let $T=2$, $h=(3,6/5)$, $B=3$. Choose $(2,1)$ with probability $p$ and $(1,2)$ otherwise. Its profile is
\[
 V_p(z)=\frac z2\left[9(1-p/2)(1-6z/5)^2+\frac{18}{25}(1+p)\right].
\]
The following two identities give a saddle point for the noise objective,
\[
 \frac{108}{175}-V_{2/7}(z)=\frac{972}{175}(1-z)(z-1/3)^2,
 \qquad
 \frac9{14}V_p(1/3)+\frac5{14}V_p(1)=\frac{108}{175}.
\]
The first right-hand side is nonnegative for $z\in[0,1]$. Also $V_0(1/3)>108/175$ and $V_1(1)>108/175$. A random choice strictly improves on both deterministic plans. This example does not require \eqref{eq:clean}.

\paragraph{The exact cost of integer batches.}
Let $h=(1,1/2)$ and $B=3$. At $z=1$ the relaxed objective is $(1/b_1+1/b_2)/8\ge1/6$. Equal real batches $b_1=b_2=3/2$ attain this lower bound on the whole interval since
\[
 \frac16-\frac z3\left[(1-z/2)^2+1/4\right]
       =\frac{(1-z)^2(2-z)}{12}\ge0 .
\]
Both integer splits give $3/16$ at $z=1$. Mixing them equally multiplies the entire relaxed profile by $9/8$, so the optimal ratio is exactly $9/8$.

\section{The finite Canopy certificate}\label{app:cert}

\paragraph{Input.}
For $T=74$, draw from the 17-node law in \citet[Algorithm~1]{canopy} with 75 slots. The eight leaves in order have probabilities
\[
 (1566,2059,981,1350,1215,1190,1205,434)/10^4
\]
and respectively $(72,71,71,70,72,70,71,70)$ positive steps. Each path has the same largest step $65.2636$ to four decimals. The original order uses all 74 slots including padding. Every allocation reserves one sample per slot. In the final-unit variant we replace one padding zero, then assign the residual samples in Algorithm~\ref{alg:transfer} by \eqref{eq:greedy} with weights $g_i^2$. Ties in the integer rule favor the earlier step.

\paragraph{Original order.}
At $z=1$, the endpoint scores $w_t=a_{qt}(1)$ admit a price $\nu_q$ on each path with
\[
  \max_t \frac{w_t}{b_t(b_t+1)}
   \le \nu_q\le
  \min_{t:b_t>1}\frac{w_t}{b_t(b_t-1)} .
\]
No transfer can improve the allocation. The Lean certificate verifies these inequalities and upper bounds the profile at all curvatures by its value at one. The resulting worst-case noise lies in $[9.902417375,9.902417376]$. A second comparison bounds the noise for each fixed admissible Hessian by $0.993$ times the equal-batch value, strictly when that value is positive. Both comparisons use the supplied rational law and finite noise oracle. The diagonal hard instance of Theorem~\ref{thm:game} extends the minimax conclusion to the predictable setting.

\paragraph{Capped order.}
For a cell $I=[l/256,r/256]$ with $r=l+4$ and rational step $a/d$, the maximum squared factor is
\[
 \frac{\max\{(256d-la)^2,(256d-ra)^2\}}{(256d)^2}.
\]
Starting from one, multiply the squared envelope by this fraction, round upward conservatively in units of $2^{-40}$ and take the maximum with one. A kernel check bounds every value by $65^2$ and verifies that the new lists are permutations of the original step fractions. The proof works for arbitrary start and end indices. This limits amplification of a single perturbation through a block. Many perturbations can still accumulate.

\subsection{Two curvatures and one sample transfer}\label{app:twopoint}

\begin{figure}[ht]
\centering
\includegraphics[width=.92\textwidth]{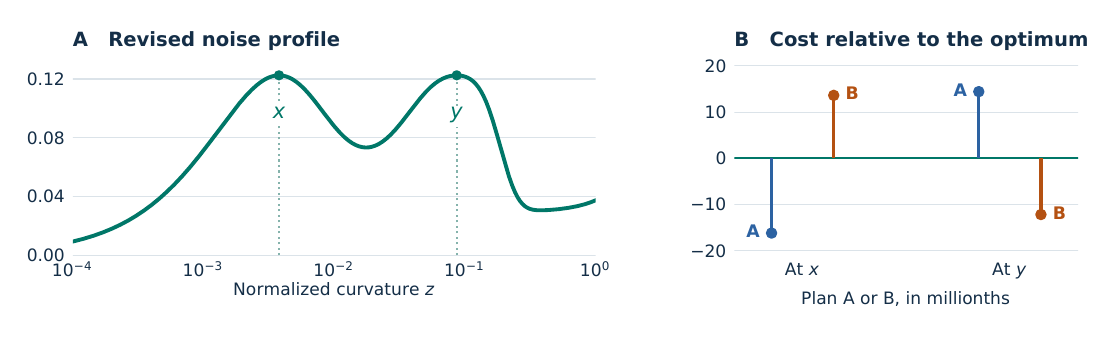}
\caption{The two peaks of the capped allocation. At $x$ plan A has lower noise, and at $y$ plan B has lower noise. The transfer almost equalizes the peaks in expectation. The vertical scale on the right is in millionths of the noise coefficient.}
\label{fig:proofpeaks}
\end{figure}

In the first capped order, optimizing only at $z=1$ raises worst-case noise above 12, with a peak near $z=0.051$. For $L_0=0.12246873766911572418$ the fixed-order optimum satisfies
\begin{equation}
 L_0\le V^\star\le\Var_{\rm mix}\le L_0+10^{-20}.
 \label{eq:interval}
\end{equation}
A two-curvature price certificate gives the lower bound even with feedback. A polynomial identity proves the upper bound over $[0,1]$. A second identity shows every single-curvature witness falls more than $4.97\times10^{-7}$ short of $V^\star$. Proposition~\ref{prop:two} gives a unique two-atom dual measure. Figure~\ref{fig:proofpeaks} shows the contact points.

Use the two-point measure $\mu=\lambda\delta_x+(1-\lambda)\delta_y$ with exact rational parameters
\[
 x=0.003783669973566790,\quad
 y=0.086583909398167055,\quad
 \lambda=0.471590680751782714 .
\]
On each capped path construct plan A by \eqref{eq:greedy} with scores
$c_{qt}=\lambda a_{qt}(x)+(1-\lambda)a_{qt}(y)$. Compare marginal gains as exact rationals. On path 3 the cost of removing the last sample at update 53 exceeds the gain from adding one at update 57 by only $5.87\times10^{-21}$, to three significant figures. Construct plan B from A by moving one sample from update 53 to update 57 on path 3 only, numbering from one. The two counts are $(22,73)$ in A and $(21,74)$ in B. Choose A with probability $0.457316584786745$ and B otherwise, independently of the path and observations. These instructions specify all batches without a numerical optimizer. Each path retains 74 updates and uses exactly 592 samples.

\paragraph{Lower bound for all batch policies.}
For each path a nonnegative price $\nu_q$ satisfies
\[
 \nu_q b_{qt}(b_{qt}-1)\le c_{qt}\le\nu_q b_{qt}(b_{qt}+1)
\]
for its best reply. These inequalities imply that $b_{qt}$ minimizes $c_{qt}/n+\nu_q n$ over integers $n\ge1$. Summing cancels the budget penalty. The certified weighted cost of the best replies is at least
$L_0=0.12246873766911572418$. For feedback policies use a diagonal quadratic with eigenvalues $x,y$, initialized at the minimizer, and independent symmetric signs of variances $\lambda/b_t,(1-\lambda)/b_t$. Conditional second moments obey the same recursion because the batch is chosen before the fresh signs. The price comparison applies on every realization under the budget. Averaging proves the same lower bound for history-dependent choices.

\paragraph{A polynomial certificate for the entire interval.}
For a deterministic plan $b$ define
\[
 v_{q0}=0,\qquad v_{qt}=(1-zh_{qt})^2v_{q,t-1}+h_{qt}^2/b_{qt},
 \qquad V_b(z)=\tfrac z2\sum_q p_q v_{q,74}.
\]
The first update contributes a constant to $v_{q1}$, so the degree of $V_b$ is at most 147. The mixture profile $V$ obeys the same degree bound. For $U_0=L_0+10^{-20}$ we use the following Markov--Luk\'acs identity with positive integers $M,G$, integer polynomials $A_0,B_0$ of degree at most 73 and nonnegative integer coefficients $a_j,b_j$,
\[
 M(U_0-V(z))=
 z\left(GA_0(z)^2+\sum_{j=0}^{73}a_jz^{2j}\right)
 +(1-z)\left(GB_0(z)^2+\sum_{j=0}^{73}b_jz^{2j}\right).
\]
Each term on the right is nonnegative on $[0,1]$. To find the factors we subtract $10^{-24}\sum_{j=0}^{147}z^j$ from the slack, substitute $z=(2+u+u^{-1})/4$ and fit a real spectral factor to its autocorrelations. The cosine and sine parts of the centered factor give the two squares. Round the polynomial coefficients to multiples of $2^{-448}$ and clear denominators. If the residual after the squares is $\sum_i e_i z^i$, taking $b_j=e_{2j}$ and $a_j=e_{2j}+e_{2j+1}$ restores the identity. Both lists are nonnegative for the supplied witness.

Lean relates integer execution to the real recurrence, checks the path and mixture probabilities, the batch counts and all denominators, then verifies equality at $0,1,\ldots,147$. A polynomial of degree at most 147 with 148 distinct roots vanishes identically. This proves the bound at every real curvature in the interval. Only the resulting integer identity needs verification. For a finite conditional oracle with fixed coordinate variance weights in a supplied eigenbasis, the second-moment induction transfers this upper bound to expected excess loss.

\paragraph{A single curvature is insufficient.}
Let $V_A,V_B$ denote the profiles of the two plans. Put $\rho(z)=12(1-z)/25$. For each $z$ a best reply costs at most
\[
 \min\{V_A(z),V_B(z)\}\le
 \rho(z)V_A(z)+(1-\rho(z))V_B(z)\le0.12246824 .
\]
A further exact certificate uses the degree bound 148 and 149 distinct evaluation points. The curvature-dependent mixture only bounds the pointwise minimum. It is unavailable to a preselected policy. Since $L_0-0.12246824>4.97\times10^{-7}$, every one-atom witness misses the value by more than this amount. This calculation separates one from two atoms even at the tolerance of \eqref{eq:interval}.

\paragraph{Exact support of the optimum.}
We now distinguish the exact saddle point from its rational approximation. Write $p_0=0.457316584786745$, $F_p=pV_A+(1-p)V_B$ and $\Delta=V_A-V_B$. Let $I,J$ be closed intervals centered at the rational $x,y$ above, of radii $10^{-10}$ and $10^{-9}$, respectively. Set $p_\pm=p_0\pm10^{-14}$.

\begin{proposition}\label{prop:two}
For this fixed capped order, an optimal policy mixes just A and B. The optimal dual measure is unique. It has exactly two atoms, one in each of $I,J$.
\end{proposition}
\begin{proof}
The rational checks below give $F_{p_-}<L_0$ outside the interior of $I$, and $F_{p_+}<L_0$ outside the interior of $J$. Both profiles have negative second derivative throughout both intervals. Also $\Delta<0$ on $I$ and $\Delta>0$ on $J$.

Every $F_p$ has maximum at least $L_0$ by the rational lower certificate. For $p\in[p_-,p_+]$, affinity in $p$ excludes any maximizer outside the two intervals. The two restricted maxima are continuous in $p$ since $|F_p-F_{p'}|\le|p-p'|\max|\Delta|$. The first decreases strictly and the second increases strictly. Their order reverses at the two endpoints, so they agree at one interior weight $p_\star$. Strict concavity gives exactly two global maximizers $u\in I,v\in J$ there.

Put $\lambda_\star=\Delta(v)/(\Delta(v)-\Delta(u))$. Under $\lambda_\star\delta_u+(1-\lambda_\star)\delta_v$ the two plans have equal cost. They differ only by the stated transfer, so its removal and addition prices coincide. The remaining price comparisons below show that A is a best reply, hence B is too. This proves the saddle inequalities. Any optimal measure must be supported on $\{u,v\}$ and must equalize both plans because $0<p_\star<1$. The displayed weight is the only solution.
\end{proof}

\paragraph{Finite sign checks.}
The following checks use integer and rational arithmetic independently of the Lean enclosure. They avoid constructing algebraic coordinates for $u,v$. For each endpoint weight, expand $L_0-F_p$ by the variance recurrence. Round each signed path contribution to each coefficient down to a multiple of $10^{-45}$. The resulting polynomial $Q$ and its second derivative are lower bounds on the corresponding quantities for $z\ge0$, coefficient by coefficient. To prove positivity on $[a,b]$, test that all coefficients of
\[
 (1+t)^d Q\big((a+bt)/(1+t)\big),\qquad d=\deg Q,
\]
are strictly positive. This includes $b$ by the leading coefficient. Bisect a cell on failure. The two exterior intervals at $p_-$ take 1 and 29 cells, and those at $p_+$ take 30 and 1. The same test for $Q''$ succeeds without subdivision on $I,J$.

For prices, bound each squared suffix factor on $I$ and on $J$ by its endpoint extrema, including zero in the range when a root is inside. Multiply the nonnegative intervals in \eqref{eq:scores}. On path 3,
\[
 \Delta(z)/p_3=a_{3,57}(z)/(73\cdot74)-a_{3,53}(z)/(21\cdot22).
\]
These bounds give the stated signs and opposite signs of $w\Delta(u)+(1-w)\Delta(v)$ at $w=\lambda\pm10^{-5}$, uniformly over the two intervals. Hence $\lambda_\star$ lies between these endpoints. Use the same interval products and the two weight endpoints to bound each integrated marginal price. On every other path the smallest removal cost exceeds the largest addition gain. On path 3, every other gain lies below the lower bound on the removal cost at 53, and every other removal costs more than the upper bound on the gain at 57. This leaves only the exact tie established in the proof. Given continuity and strict monotonicity of the restricted maxima and the price inequalities, Lean checks the unique crossing, the balancing weight and the final comparison with competing profiles. The interval and sign checks are separate.

\begin{figure}[ht]
\centering
\includegraphics[width=.76\linewidth]{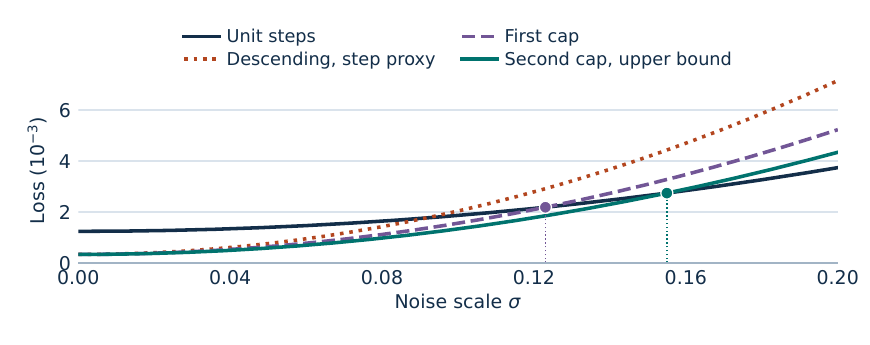}
\caption{Worst expected loss $\bias+\sigma^2\Var$ at $R=1$ and $B=592$ using rounded coefficients. Markers show the two crossings with equal-batch unit steps. The second cap uses its certified upper bound.}
\label{fig:tradeoff}
\end{figure}

\paragraph{Precision and performance.}
For comparison, use the same greedy rule with $x=0.00376375071$ and $(\lambda,y)$ equal to $(0.4693780811,0.086)$ or $(0.4800048645,0.08756279154)$, choosing the first with probability $0.8145197661$. Its noise is approximately $0.122471898$. The new allocation reduces this by $0.00258\%$. The width $10^{-20}$ in \eqref{eq:interval} measures certificate precision. A separate noiseless enclosure gives $\bias\in[0.00033139,0.00033141]$. For unit steps it equals $(148/149)^{148}/298$. Together with \eqref{eq:interval} these values determine the crossing in Figure~\ref{fig:tradeoff}.

For $R=1$, the bias is approximately $0.0003314$ on each permutation and $0.0012387$ for unit steps. The unit schedule with equal batches has $\Var=1/16$. The first capped mixture therefore beats this baseline in worst-case total loss up to $\sigma\approx0.123$ (Figure~\ref{fig:tradeoff}). Using the certified upper bound for the second order gives a sufficient threshold of $\sigma=0.154$.
 
\subsection{Joint choice of order and batches}\label{app:joint}
Write $V_{\rm joint}$ for the infimum of the worst noise coefficient when each of the eight original multisets may be permuted at random before observing gradients. Batch choices can still use feedback. We study both the unrestricted permutations and those whose every contiguous product has absolute value at most 65 on $[0,1]$. All zero slots remain. Both optima satisfy
\[
 0.09994889 < V_{\rm joint} < 0.10027143 .
\]

\paragraph{Lower bound independent of the order.}
Let $n_q^0$ count zero steps. For any $z\in(0,1]$, telescoping as in Theorem~\ref{thm:cost} and applying Cauchy--Schwarz only on positive steps gives
\[
 V_{\rm joint}\ \ge\
 L_{\rm joint}(z):=\sum_q p_q\frac{(1-P_q(z))^2}{2z(B-n_q^0)}.
\]
Lean checks this pathwise inequality given the telescoping sum and budget. The positive steps receive at most $B-n_q^0$ samples. The products are permutation invariant, so this bound holds after any randomization over the orders. The same scalar curvature works across paths. At $z=19/4000$ the rational expression exceeds $0.0999488998451242$. This argument requires the order to be fixed before the gradient noise is observed.

\paragraph{A feasible solution.}
In the screening rule \eqref{eq:cap}, first try the remaining steps $h\ge21/10$ from largest to smallest. Then try the remaining smaller steps by increasing $|h-3/2|$. Resolve ties by original position. This priority gives preference to moderately damping steps when a large step would violate the cap. It was chosen on this instance. It retains exactly the same multiset and hence the same bias polynomial as the first order. The maximum envelope over 64 cells, all paths and all prefixes is less than $64.98964$.

Apply \eqref{eq:greedy} at $z=49/10000$, with ties favoring the earlier index. The resulting plan has value greater than $0.10026143$ at $z=41324383359/8796093022208$. To check a uniform upper bound, start at $[0,1]$. On each cell $[a,b]$, propagate $v_{qt}$ from Appendix~\ref{app:twopoint} using the larger of the two endpoint squares for every squared factor, rounding each new value up to the next multiple of $2^{-180}$. Use $b/2$ for the final multiplier. Retain a cell if the upper bound is at most the rational point value just given plus $10^{-5}$. Otherwise bisect. The 877 retained cells cover $[0,1]$ and the largest bound is below $0.10027143$. Thus this feasible plan costs at most $1.00323$ times either optimum. The calculation uses rational arithmetic. It does not assert that this order or its batches attain the infimum.

\paragraph{Control with freely chosen steps.}
To test what the multiset restriction costs, take two copies of the following twelve rounded reciprocal roots from Appendix~\ref{app:depth},
\[
 (63.66,16.17,7.38,4.31,2.89,2.13,1.68,1.40,1.22,1.11,1.04,1.00),
\]
and 50 copies of $(S-207.98)/50$, using the exact common sum of the 74-step paths. This deterministic control matches the update and sample counts, step sum and cap. Screen candidates in descending order by \eqref{eq:cap} and price batches at $z=0.007$. The same endpoint procedure, applied also to $P^2$ and rounding up in units of $10^{-20}$, gives $\bias\le0.000329$ and $\Var\le0.109$ on 291 cells. It improves both coefficients over the first capped mixture. The second capped order has lower noise than this control, whose profile exceeds $0.10629$ at $z=0.0047$. The joint bound above concerns the eight given multisets only.

\subsection{A comparison across horizons}\label{app:horizons}

Take $B=8(T+1)$, retaining all original zero slots. For the original and descending orders append one more zero for a common update count. For the modified order append a unit step instead. The length-based allocation applies the floor rule of Algorithm~\ref{alg:transfer} to the stated list using its actual sum. Distribute leftovers by decreasing fractional remainder with earlier slots breaking ties. The equal allocation uses eight samples per slot. Normalize each profile as $BV(z)/\sum_i g_i$ to isolate amplification per unit step sum. These conventions differ from the padding and tie rules of the dedicated $T=74$ experiments.

We sum over the complete path law for $T\le74$. The first three laws are deterministic. For each longer horizon, draw 32 paths with generator seeds 481001--481032, reusing each draw across all methods. Evaluate the path-averaged profile in binary64 using log suffix magnitudes on the union of 1,025 equally spaced points on $[0,1]$, 1,025 geometric points from $10^{-9}$ to one, their reflections about $1/2$, and $1/(S+1)$. We maximize after averaging. The resulting grid values are descriptive. They give no continuum upper bound.

\begin{table}[!ht]
\centering
\caption{\textbf{Canopy profiles and forward execution.} \textbf{A.} Grid maximum of $BV(z)/\sum_i g_i$. The last two columns isolate batching for the same steps. \textbf{B.} Mean noiseless loss over the same 32 draws at four horizons. Both orders retain all slots and append a unit step. The reference is common to both orders. The counts give draws with absolute relative error above $1\%$.}
\label{tab:horizons}
\small
\begin{tabular*}{.93\linewidth}{@{\extracolsep{\fill}}rrrrrr@{}}
\toprule
\textbf{A.} & Original & \multicolumn{2}{c}{Descending} & \multicolumn{2}{c}{Descending $+1$}\\
\cmidrule(lr){3-4}\cmidrule(l){5-6}
$T$ & Equal & Equal & By length & Equal & By length\\
\midrule
15 & 6.8462 & 0.5105 & 0.8123 & 0.2901 & 0.4094\\
31 & 14.3159 & 0.4371 & 0.8177 & 0.4268 & 0.3351\\
63 & 40.3307 & 0.6892 & 0.3418 & 0.6820 & 0.3832\\
74 & 50.5582 & 0.8871 & 0.2757 & 0.8795 & 0.3672\\
127 & 89.4185 & 1.4357 & 0.2309 & 1.4296 & 0.3058\\
255 & 28.0111 & 2.8826 & 0.2269 & 2.8776 & 0.3688\\
511 & 67.9474 & 5.7492 & 0.2290 & 5.7452 & 0.2929\\
1023 & 36.0797 & 11.5248 & 0.2277 & 11.5216 & 0.2330\\
2427 & 86.3814 & 27.7438 & 0.2313 & 27.7414 & 0.2348\\
4897 & 175.8092 & 57.6786 & 0.2368 & 57.6766 & 0.2754\\
\bottomrule
\end{tabular*}

\medskip
\begin{tabular*}{.96\linewidth}{@{\extracolsep{\fill}}rrrrrr@{}}
\toprule
\textbf{B.} & \multicolumn{3}{c}{Mean terminal loss} & \multicolumn{2}{c}{Above $1\%$}\\
\cmidrule(lr){2-4}\cmidrule(lr){5-6}
$T$ & Reference & Original $+1$ & Descending $+1$ & Original $+1$ & Descending $+1$\\
\midrule
127 & $5.7265\times10^{-5}$ & $5.7265\times10^{-5}$ & $8.4278\times10^{10}$ & $0/32$ & $32/32$\\
255 & $5.9512\times10^{-7}$ & $5.9512\times10^{-7}$ & $4.8964\times10^{58}$ & $0/32$ & $32/32$\\
511 & $3.1038\times10^{-10}$ & $3.1038\times10^{-10}$ & $3.0380\times10^{153}$ & $0/32$ & $32/32$\\
1023 & $2.1376\times10^{-13}$ & $2.1376\times10^{-13}$ & $1.7116\times10^{344}$ & $0/32$ & $32/32$\\
\bottomrule
\end{tabular*}
\end{table}

For the last column of Table~\ref{tab:horizons}A the maximizing grid point is $z=1$ at all ten horizons. At that endpoint the unit step cancels every earlier contribution, so the displayed maximum is $B\,\E_q[1/b_{\rm last}]/(2(S+1))$ for the empirical path law. This identifies a source of variation across horizons. A final unit step can inject more noise than it removes. For instance, at $T=74$ the descending order with batching by length has a smaller grid maximum than its modified counterpart. This behavior is consistent with the obstruction in Section~\ref{sec:proof}, which establishes a need for an extra step on some multisets.

\paragraph{Forward precision on matched paths.}
In Table~\ref{tab:horizons}B we use the same seeds, retaining repeated paths (16, 29, 32 and 32 distinct paths in ascending horizon order), on the noiseless quadratic of Appendix~\ref{app:fp} at $j=64$. Take $x_0=(1,0)^\top$, $w=(3,4)^\top$ and $H=\lambda I+(1-\lambda)ww^\top/25$ with $\lambda=17/8192$. We hold the final unit step fixed and permute only the original $T$ slots. Each multiplication, addition and subtraction rounds separately in binary64. We evaluate both the loss at the stored coordinates and the reference eigenvalue products from the rational steps at 90 decimal digits.

In original order the largest relative loss error was below $1.43\times10^{-12}$. After sorting, the ratio of mean loss to mean reference loss was $1.47\times10^{15}$ already at $T=127$. At $T=1{,}023$ the sorted coordinates remained finite, but every sorted loss exceeded the binary64 range. The exact products agree path by path. The forward updates incur errors that the log-suffix calculation in panel~A bypasses. At $T=127$ all 32 paths contain a step $h\simeq132.068$. Its single factor has $|1-h|>131$ at $z=1$, so no permutation can meet a cap of 65.

\paragraph{Variation across sampled paths.}
At each of the six longer horizons we drew 4,096 bootstrap samples of 32 paths with replacement. A sampled index carries all five profiles, including their full curvature grids. We recomputed the maximum of each resampled mean before taking differences. The middle 95\% of the equal-minus-length differences for the modified order lay in $[1.106,1.143]$ at $T=127$ and $[56.47,58.39]$ at $T=4{,}897$. The corresponding ranges were positive at all six horizons. For the length-based rule alone the middle 95\% at $T=2{,}427$ was $[0.2312,0.2621]$. At the other five horizons its endpoints agreed to four decimal places. Repeated paths and identical allocations at the terminal unit step can suppress this variation. The resampling measures sensitivity to paths already observed and cannot detect rare paths missing from the sample.

\subsection{Direct stochastic test on quadratics}\label{app:stochastic}

We test the suffix formula against forward noisy updates, separately from maximizing it over the spectrum. Let $H=\operatorname{diag}(19/4000,1)$, $x_0=0$ and $\xi_t=(1,1)^\top Z_t/\sqrt{2b_t}$ for independent standard normal $Z_t$. This rank-one covariance has fixed trace after rescaling and does not commute with $H$. Starting at the minimizer isolates the noise term. For each path and condition, run 4,096 independent trajectories in binary64. With path means $\bar f_q$ and unbiased sample variances $s_q^2$, estimate the expected objective by $\sum_q p_q\bar f_q$ with standard error $(\sum_q p_q^2s_q^2/4096)^{1/2}$. Compute the prediction independently by multiplying suffixes in reverse. It is the mean of the profile at the two eigenvalues.

\begin{table}[ht]
\centering
\caption{Expected terminal noise on one fixed quadratic and the corresponding forward simulation. Each entry gives prediction, empirical mean and one standard error. Each condition uses 32,768 trajectories. The original order uses equal batches. The last two methods follow Algorithm~\ref{alg:transfer} with zero replacement and Appendix~\ref{app:joint}, respectively.}
\label{tab:forward}
\small
\setlength{\tabcolsep}{3pt}
\begin{tabular*}{\textwidth}{@{\extracolsep{\fill}}lrrrrrrrrr@{}}
\toprule
&\multicolumn{3}{c}{$B=148$}&\multicolumn{3}{c}{$B=592$}&\multicolumn{3}{c}{$B=2{,}368$}\\
\cmidrule(lr){2-4}\cmidrule(lr){5-7}\cmidrule(l){8-10}
Order & Theory & Mean & SE & Theory & Mean & SE & Theory & Mean & SE\\
\midrule
Original &47.69369&47.36844&.37508&11.92342&11.89083&.09361&2.98086&2.99260&.02356\\
Sorted $+1$&.46461&.46214&.00273&.18055&.18027&.00114&.04167&.04163&.00026\\
Second cap order&.35017&.35030&.00213&.09922&.09870&.00058&.02501&.02512&.00015\\
\bottomrule
\end{tabular*}
\end{table}
All nine absolute discrepancies are below one estimated standard error. This checks the response calculation under the stated oracle. The worst-case and continuum claims rely on the mathematical bounds.

\subsection{Sensitivity to floating-point arithmetic}\label{app:fp}
A large intermediate state can erase information even when the final exact response is small. To isolate this effect we run the same scalar-step recurrence on a rotated two-dimensional quadratic, with no gradient noise and $x_0=(1,0)^\top$. For $j=1,\dots,64$, set
\[
 H_j=\frac{j}{64}\frac{1}{16384}
 \left[34 I+654\begin{pmatrix}9&12\\12&16\end{pmatrix}\right].
\]
Its eigenvalues are $j/64$ and $(17/8192)j/64$. The entries are exactly representable in both precisions. We compute each coordinate of $H_jx$ by two multiplications and an addition, then multiply by the step and subtract. Each elementary operation uses the indicated precision without a fused multiply-add. Step fractions are converted through binary64. The loss is evaluated in binary64 at the stored final coordinates and averaged over the eight paths. For the reference, we evaluate the two eigendirection products using rational arithmetic before converting their weighted loss to binary64.

The Silver comparison uses the same Hessians, starting point and operation order. We use the 63 steps of Appendix~\ref{app:canopy} with $m=6$. An inert zero in slot 64 allows a comparison with a final unit step. We apply \eqref{eq:cap} without changing the cap, grid or priority. For the reference loss, treat each stored binary64 step as a rational number. Thus the comparison measures arithmetic error after the initial encoding of the steps. The maximum cell envelope of the capped Silver order is less than 34, both for these inputs and for the exact algebraic steps.

\begin{table}[!ht]
\centering
\caption{Absolute relative error in terminal loss over 64 rotated quadratics. Canopy uses the path mean and Silver has a single path. Each variant is compared with its own exact response. The counts refer to binary32.}
\label{tab:precision}
\small
\begin{tabular*}{.97\textwidth}{@{\extracolsep{\fill}}llrrrr@{}}
\toprule
&&\multicolumn{3}{c}{Binary32}&Binary64\\
\cmidrule(lr){3-5}\cmidrule(l){6-6}
Schedule & Order & Median & Maximum & Above $1\%$ & Maximum \\
\midrule
Canopy & Original & $2.80\times10^{-7}$ & $1.77\times10^{-6}$ & 0 & $3.22\times10^{-15}$ \\
& Descending & $2.13\times10^{-2}$ & $5.89\times10^{10}$ & 33 & $4.12\times10^{-4}$ \\
& Descending $+1$ & $2.13\times10^{-2}$ & $5.89\times10^{10}$ & 33 & $4.12\times10^{-4}$ \\
& First cap & $1.53\times10^{-6}$ & $1.75\times10^{-5}$ & 0 & $3.42\times10^{-14}$ \\
& Second cap & $1.00\times10^{-6}$ & $1.88\times10^{-5}$ & 0 & $3.18\times10^{-14}$ \\
\midrule
Silver & Original & $4.04\times10^{-7}$ & $1.99\times10^{-6}$ & 0 & $4.22\times10^{-15}$ \\
& Descending & $2.03\times10^{-3}$ & $1.54\times10^5$ & 29 & $6.74\times10^{-6}$ \\
& Descending $+1$ & $2.03\times10^{-3}$ & $1.54\times10^5$ & 29 & $6.85\times10^{-6}$ \\
& Capped & $5.16\times10^{-7}$ & $1.19\times10^{-5}$ & 0 & $3.77\times10^{-14}$ \\
\bottomrule
\end{tabular*}
\end{table}

At $j=64$, the original and capped orders give binary32 losses near $2.09\times10^{-4}$ for Canopy and $2.95\times10^{-4}$ for Silver. Descending order gives $1.06\times10^7$ and $6.29$, respectively (Table~\ref{tab:precision}). The final unit step cannot recover information lost earlier.

\paragraph{Changing orientation and condition number.}
We expanded the diagnostic to $H=s[\lambda I+(1-\lambda)ww^\top/\|w\|^2]$, where $s=j/64$ as above, $\lambda=k/16384$, and $w$ ranges over the nine positive primitive integer pairs whose squared norm divides 50. All Hessian entries are exactly representable in binary32, as checked before running the updates. The calculation includes the previous 64 cases at $k=34$, $w=(3,4)$. We compare each terminal objective, averaged over paths for Canopy, to its order-specific rational value. This deterministic grid measures sensitivity to rotation and curvature, without estimating a failure probability.

\begin{table}[!ht]
\centering
\caption{Binary32 errors above $1\%$ among 576 instances per value of $k$. The last row for each schedule gives the largest absolute loss error across all 1,728 instances. Silver uses only the first cap rule.}
\label{tab:stress}
\small
\begin{tabular*}{\linewidth}{@{\extracolsep{\fill}}llrrrrr@{}}
\toprule
Schedule & $k$ & Original & Descending & Descending $+1$ & First cap & Second cap\\
\midrule
Canopy & 34 & 0 & 304 & 304 & 0 & 0\\
& 1,634 & 0 & 356 & 358 & 0 & 0\\
& 8,184 & 0 & 304 & 319 & 67 & 36\\
& Max.\ absolute & $5.49\times10^{-10}$ & $1.60\times10^8$ & $1.59\times10^8$ & $7.58\times10^{-9}$ & $3.92\times10^{-9}$\\
\midrule
Silver & 34 & 0 & 254 & 254 & 0 & ---\\
& 1,634 & 0 & 346 & 350 & 0 & ---\\
& 8,184 & 0 & 303 & 316 & 55 & ---\\
& Max.\ absolute & $8.66\times10^{-10}$ & $1.57\times10^3$ & $1.57\times10^3$ & $6.88\times10^{-9}$ & ---\\
\bottomrule
\end{tabular*}
\end{table}

All capped errors above $1\%$ occurred at reference losses below $2.04\times10^{-40}$ for Canopy or $2.09\times10^{-39}$ for Silver. The original orders had the smallest maximum absolute errors in Table~\ref{tab:stress}. A scalar binary32 replay with an 85-digit reference confirmed all 6,912 Silver classifications.

\subsection{A shorter schedule under a spectral restriction}\label{app:bands}
Restrict Lemma~\ref{lem:noise} to $K=[0,0.10]\cup[0.96,1]$, with maxima $\bias_K,\Var_K$. Following the idea of cyclic design for spectral gaps \citep{goujaud}, repeat $(21,1)$ eleven times and $(7,1)$ four times, giving sum $274$. For $h=21,7$, checking band endpoints and stationary points gives $|(1-hz)(1-z)|\le1$ on $K$. Reserve eight samples for the last step and one elsewhere. Apply \eqref{eq:greedy} at $z=0.0047$, breaking ties by smaller index, until all 480 samples are assigned. The resulting batch pairs are
\[
\begin{aligned}
 &(18,1), (20,1), (23,1), (25,1), (28,1), (31,2), (35,2), (39,2),\\
 &(44,2), (49,2), (54,3), (19,3), (19,3), (20,3), (21,8).
\end{aligned}
\]

\begin{figure}[ht]
\centering
\includegraphics[width=.86\textwidth]{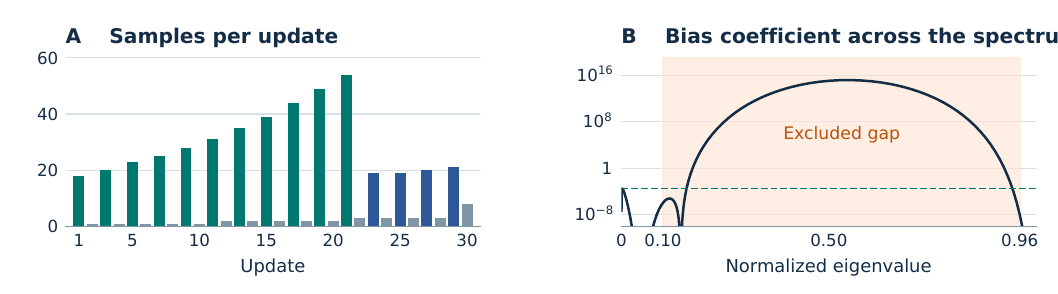}
\caption{Two-band schedule and noiseless coefficient. The dashed bound holds on $K$, excluding the shaded gap.}
\label{fig:bands}
\end{figure}

\paragraph{A uniform bound on both bands.}
Starting with $d_0=1,v_0=0$, set $d_t=(1-zh_t)^2d_{t-1}$ and $v_t=(1-zh_t)^2v_{t-1}+h_t^2/b_t$. The two coefficients are the maxima over $K$ of $zd_{30}/2$ and $zv_{30}/2$. On each closed cell $[\ell,u]$ replace every squared multiplier by $\max\{(1-\ell h_t)^2,(1-u h_t)^2\}$, and the final $z/2$ by $u/2$. Convexity of the multiplier and nonnegativity of the recurrences give simultaneous upper bounds. Start with the two bands and bisect any failing cell, rounding the midpoint down to the grid of spacing $10^{-8}$. Exact integer comparisons after clearing denominators give 455 cells on the low band and one on the high band, covering both endpoints in each case. They certify
\[
 \bias_K\le 0.000331,\qquad \Var_K\le 0.122460,\qquad
 \E f_H(x_{30})\le 0.000331\,\norm{x_0}^2+0.122460\,\sigma^2 .
\]
Lean checks coverage and the recurrence, then lifts the bounds to conditional finite noise in a supplied eigenbasis. Separate exact rational evaluations of the capped mixture at $0.001761$ and $0.086584$ give $\bias_K>0.00033139$ and $\Var_K>0.1224687$, respectively. Both witnesses lie in $K$. This compares two feasible schedules and leaves the optimum on $K$ open.

\paragraph{Failure in the gap.}
At $z=1/2$ the two pairs multiply the residual by $-19/4$ and $-5/4$. Consequently $zd_{30}/2=(19/4)^{22}(5/4)^8/4>10^{15}$. The bound requires a spectral enclosure. Sampled eigenvalues alone cannot certify it.

\clearpage
\section{Changing curvature and state-dependent noise}\label{app:nonquad}

\subsection{First-step sensitivity}

The checkpoint bound of \citet[Lemma~2.4]{ye} already gives a worst-case lower bound of order $S$ for descending Silver. \citet[Eq.~6.3]{geometry} moves the largest step to the front and leaves the remaining steps in their original order. For a uniform permutation, the one-dimensional lower bound of \citet[Thm.~1.1]{information} at window length one permits exponentially larger mean loss on a different objective. Proposition~\ref{prop:change} instead determines the loss up to a universal factor from the first step alone, on the same piecewise quadratic for every order at each horizon. Its mean and median are specific to that family.

Let $H_1$ denote the first step under any law on permutations. By Proposition~\ref{prop:change}, retaining $O(1/S)$ on this family is equivalent to $\E(H_1-1)^2=O(1)$. For uniform order, $2^{m-1}$ of the $2^m-1$ steps are $\sqrt2$. Hence the median loss has order $1/S$. Counting by the powers of two dividing the original index gives
\[
 \E(H_1-1)^2
 =\frac{\rho^{2m-4}}{T}\sum_{j=0}^{m-1}(2/\rho^2)^j
 =\Theta(D^2/T).
\]
Thus expected loss is $\Theta(D/T)$. Putting a unit step first would solve this instance immediately.

\subsection{A smooth two-dimensional perturbation}\label{app:perturb}

\citet[Appendix~F.2]{fractal} report nonconvergence of a Chebyshev schedule on a log-cosh objective. Here we vary curvature continuously while holding the local quadratic model and the noise law fixed. Let $H=\operatorname{diag}(1/200,1)$, $u=(1/20,1/\sqrt{2})^\top$ and $w=u^\top x$. Set
\[
 f_\theta(x)=\tfrac12 x^\top Hx+\theta\left(\log\cosh w-\tfrac12 w^2\right),
 \qquad \theta\in\{0,0.01,0.1,0.5,0.9\}.
\]
The Hessian equals $H-\theta\tanh^2(w)uu^\top$. Since $u^\top H^{-1}u=1$, Cauchy--Schwarz gives $uu^\top\preceq H$. Consequently $(1-\theta)H\preceq\nabla^2 f_\theta\preceq H\preceq I$. Every objective has minimizer zero and Hessian $H$ there. At two points with different $\tanh^2(w)$ the Hessians fail to commute for $\theta>0$, because $u$ is not an eigenvector of $H$.

\paragraph{Protocol.}
From $x_0=(0,1)^\top$ run Silver ($m=6$) in its original, descending and capped orders. The cap uses \eqref{eq:cap} with decreasing priority. Append one zero to each list. A fourth variant replaces the zero in descending order by a unit step. Compare batches of eight with the floor rule of Algorithm~\ref{alg:transfer} using the actual sum of each list. Allocate leftovers by decreasing fractional remainder rounded to 12 decimal places, breaking ties by shorter step then earlier slot. The first three orders have identical multisets of step and batch pairs.

Each of 32,768 independent streams contains 512 independent standard normals. Use consecutive groups of $b_t$ draws, adding their mean times $0.1(1,1)^\top/\sqrt2$ to the gradient. Sharing each stream across all forty configurations permits paired comparisons even when batch boundaries move. Standard errors divide the sample standard deviation of the paired differences by $\sqrt{32{,}768}$. We did not optimize orders or budgets on these results.

\clearpage

\begin{table}[!ht]
\centering
\caption{Silver stress test. Noiseless and mean noisy terminal losses in units of $10^{-3}$. The last column reports the paired difference with one standard error. Figure~\ref{fig:perturb}B shows two standard errors. Rows with a final unit step use a different multiset.}
\label{tab:nonquad}
\small
\begin{tabular*}{.95\linewidth}{@{\extracolsep{\fill}}clrrrr@{}}
\toprule
$\theta$ & Order & Noiseless & Equal & By length & (By length $-$ Equal) $\pm$ SE\\
\midrule
0 & Silver & 0.01275 & 3.675 & 3.947 & $0.273\pm 0.035$\\
 & Descending & 0.01275 & 1.596 & 1.930 & $0.334\pm 0.014$\\
 & Capped & 0.01275 & 1.980 & 1.956 & $-0.024\pm 0.016$\\
 & Descending $+1$ & 0.00000 & 1.145 & 1.249 & $0.104\pm 0.008$\\
\midrule
0.01 & Silver & 0.01260 & 3.622 & 3.861 & $0.239\pm 0.034$\\
 & Descending & 0.00338 & 1.592 & 1.922 & $0.329\pm 0.014$\\
 & Capped & 0.00468 & 1.977 & 1.948 & $-0.029\pm 0.016$\\
 & Descending $+1$ & 0.00006 & 1.151 & 1.251 & $0.100\pm 0.009$\\
\midrule
0.1 & Silver & 0.01130 & 3.356 & 3.450 & $0.094\pm 0.030$\\
 & Descending & 0.00687 & 1.648 & 1.937 & $0.289\pm 0.015$\\
 & Capped & 0.01654 & 2.011 & 1.963 & $-0.048\pm 0.016$\\
 & Descending $+1$ & 0.00680 & 1.209 & 1.271 & $0.061\pm 0.009$\\
\midrule
0.5 & Silver & 0.00755 & 3.064 & 3.005 & $-0.058\pm 0.026$\\
 & Descending & 0.35436 & 2.291 & 2.344 & $0.053\pm 0.017$\\
 & Capped & 0.22863 & 2.265 & 2.182 & $-0.083\pm 0.017$\\
 & Descending $+1$ & 0.35083 & 1.847 & 1.675 & $-0.172\pm 0.012$\\
\midrule
0.9 & Silver & 0.00544 & 2.981 & 2.858 & $-0.123\pm 0.024$\\
 & Descending & 2.92106 & 5.374 & 4.986 & $-0.388\pm 0.027$\\
 & Capped & 1.35656 & 3.444 & 3.323 & $-0.121\pm 0.020$\\
 & Descending $+1$ & 2.89194 & 4.902 & 4.295 & $-0.607\pm 0.024$\\
\bottomrule
\end{tabular*}
\end{table}

\paragraph{Why equal batches can win on the quadratic.}
The guarantee in Theorem~\ref{thm:cost} controls a maximum over curvatures. Here the covariance gives equal weight to just two. For the step list $h$ and length-based counts $b$, let
\[
 d_z=\frac{10^3\sigma^2z}{4}\sum_t h_t^2 P_{>t}(z)^2\big(1/b_t-1/8\big).
\]
By Lemma~\ref{lem:noise}, $d_{1/200}+d_1$ is the expected length-minus-equal contrast at $\theta=0$ in the units of Table~\ref{tab:nonquad}. The expected values use rational products of the stored steps, independently of the random draws.
\begin{center}
\small
\begin{tabular*}{.88\linewidth}{@{\extracolsep{\fill}}lrrrr@{}}
\toprule
Order & $d_{1/200}$ & $d_1$ & Expected sum & Simulated sum\\
\midrule
Silver & $-1.0263$ & $+1.3377$ & $+0.3114$ & $+0.2726$\\
Descending & $-0.4212$ & $+0.7544$ & $+0.3332$ & $+0.3341$\\
Capped & $-0.7757$ & $+0.7544$ & $-0.0213$ & $-0.0238$\\
Descending $+1$ & $-0.4128$ & $+0.5208$ & $+0.1081$ & $+0.1036$\\
\bottomrule
\end{tabular*}
\end{center}

Only the last draw survives at $z=1$ with a final unit step, so $d_1=2.5(1/3-1/8)=25/48$. The cap saves enough at $z=1/200$ to outweigh the cost at $z=1$.

\paragraph{Sensitivity to the noise direction.}
If a fraction $p$ of the noise trace lies at $z=1$, the contrast becomes $2(1-p)d_{1/200}+2p d_1$. Its sign changes at $p\simeq0.4421$ for descending order with the final unit step and $p\simeq0.5070$ for the capped order. Half of the energy at each curvature puts these two orders on opposite sides of their respective thresholds.

\paragraph{Separating the effects.}
At $\theta=0.9$, capping improved on descending order by $0.00166$ under length-based batching but trailed original Silver by $0.000465$ (paired SE $0.000018$). The cap controls products at fixed curvature. For descending order with a final unit step, the noiseless loss rose from zero to $0.002892$. Noise added $0.001403$ on average, less than the $0.002852$ for original Silver. These increments include nonlinear drift.

\clearpage
\paragraph{Noise magnitude and the final step.}
At $\theta=0.9$ we repeated the length-based runs at $\sigma=0.2$ with the same 32,768 streams and added an original-order control ending in a unit step. A $+1$ replaces the terminal zero. We recompute the integer batches for each list. In the first two rows of Table~\ref{tab:sigma}, both runs have identical multisets of step and batch pairs. The remaining rows isolate the extra step with its new allocation and the combined change.

\begin{table}[!ht]
\centering
\caption{Paired differences in mean loss at $\theta=0.9$ in units of $10^{-3}$, with one paired standard error. Each entry subtracts the second run from the first. A positive value favors the second run.}
\label{tab:sigma}
\small
\begin{tabular*}{.94\linewidth}{@{\extracolsep{\fill}}llrr@{}}
\toprule
First run & Second run & $\sigma=0.1$ & $\sigma=0.2$\\
\midrule
Descending & Silver & $+2.128\pm0.021$ & $+0.907\pm0.058$\\
Descending $+1$ & Silver $+1$ & $+3.011\pm0.014$ & $+3.353\pm0.030$\\
Silver $+1$ & Silver & $-1.573\pm0.019$ & $-5.089\pm0.065$\\
Descending $+1$ & Silver & $+1.437\pm0.024$ & $-1.736\pm0.072$\\
\bottomrule
\end{tabular*}
\end{table}

The last contrast equals the sum of the preceding two before rounding. We estimate each standard error from its own paired differences. At $\sigma=0.2$, replacing the terminal zero and reallocating batches in original order saves $0.005089$. Sorting the resulting list costs $0.003353$. The net improvement over unmodified Silver therefore coexists with a penalty for sorting at both noise levels.

\paragraph{Numerical checks.}
At $\theta=0$ all eight means agree with the quadratic expectations within 1.2 standard errors. The noiseless descending iterate norm reached $8.96\times10^9$. We replayed the noiseless case and first 32 streams at 55 decimal digits using the same binary64 inputs. Across the forty original configurations and five additional controls in Table~\ref{tab:sigma}, no loss changed by more than $5\times10^{-11}$.

\subsection{When the noise depends on the iterate}\label{app:mult}

Let $r=1/200$ and $x_0=(0,1)^\top$. At each step average eight independent gradients sampled uniformly with replacement from $f_\pm(x)=(\sqrt r\,x_1\pm x_2)^2/2$. Each component has smoothness $1+r$. Their mean $f$ is the quadratic at $\theta=0$. For the mean $s_t$ of eight independent signs, the gradient noise at $x$ is $\sqrt r\,s_t(x_2,x_1)^\top$, with conditional energy $r\|x\|^2/8$. Since $\E_{t-1}s_t=0$ and $\E_{t-1}s_t^2=1/8$, the second moments $m_t=(\E x_{t,1}^2,\E x_{t,2}^2)^\top$ obey
\[
 m_t=\begin{pmatrix}(1-rh_t)^2 & rh_t^2/8\\ rh_t^2/8 & (1-h_t)^2\end{pmatrix}m_{t-1},
 \qquad \E f(x_{64})=\tfrac12(r,1)m_{64}.
\]
For the four lists in Table~\ref{tab:nonquad} the expected losses in order are $1.8023\times10^{-5}$, $6.1897\times10^{15}$, $0.09448$ and $5.2806\times10^{15}$. The off-diagonal terms transfer energy from a large excursion in the fast direction to the slow direction, where a final unit step cannot remove it. The cap reduces this transfer on the example. Whether a bound on block gains suffices for useful guarantees under more general state-dependent noise remains open.

The \hyperlink{artifacts}{ancillary script} \texttt{anc/precision/finite\_sum.py} evaluates the recurrence in $\mathbb Q(\sqrt2)$ and checks it independently by propagating loss coefficients backwards with rational intervals. The computation uses the exact Silver steps. The conditional covariance depends on $x$ and falls outside \eqref{eq:noise}.

\end{document}